%% file: example_paper.tex
\documentclass{article}

\usepackage{microtype}
\usepackage{graphicx}
\usepackage{subfigure}
\usepackage{booktabs} 
\usepackage{multirow}
\usepackage{tabularx}
\usepackage{xcolor}
\usepackage{colortbl}
\usepackage{array}
\usepackage{lscape} 
\usepackage{rotating}
\usepackage{arydshln}
\usepackage[most,breakable,skins]{tcolorbox}
\usepackage{lipsum}
\usepackage[T1]{fontenc}

\usepackage{pdflscape}
\usepackage{hyperref}
\usepackage[breakable,skins]{tcolorbox}

\usepackage[accepted]{icml2025}

\usepackage{amsmath}
\usepackage{amssymb}
\usepackage{mathtools}
\usepackage{amsthm}

\usepackage[capitalize,noabbrev]{cleveref}

\newcommand{\ELPAC}{\textsc{ELPAC}}

\theoremstyle{plain}

\theoremstyle{definition}

\theoremstyle{remark}

\usepackage[textsize=tiny]{todonotes}

\icmltitlerunning{Learning Efficient Linguistic Protocols for Agent Communication}

\begin{document}

\twocolumn[
\icmltitle{Learning Efficient Linguistic Protocols for Agent Communication}




\begin{icmlauthorlist}
\icmlauthor{Zheng Wei Lim}{sch}
\icmlauthor{Ivan Titov}{sch,sch2}
\end{icmlauthorlist}

\icmlaffiliation{sch}{University of Amsterdam}
\icmlaffiliation{sch2}{University of Edinburgh}

\icmlcorrespondingauthor{Zheng Wei Lim}{z.w.lim@uva.nl}

\icmlkeywords{multi-agent systems, communication, efficiency}

\vskip 0.3in
]



\printAffiliationsAndNotice{}  

\begin{abstract}
Large language model (LLM) agents often exchange verbose and redundant messages, incurring substantial computational overhead. Yet shorter messages can impose greater reasoning demands on their recipients, and messages of equal length can incur different decoding costs. We propose Efficient Linguistic Protocols for Agent Communication (\ELPAC{}), a lightweight framework that accounts for three dimensions of communication efficiency: sender output length, receiver processing effort, and architecture-specific decoding efficiency. Through curriculum-based reflective optimization, \ELPAC{} learns human-readable communication protocols across multiple tasks without updating model parameters. Across five communication-intensive tasks and five model configurations, \ELPAC{} reduces output token usage by 64\% on average while maintaining comparable overall task performance. Our ablations suggest that receiver reasoning feedback can improve cross-task generalization or token efficiency, depending on the model, even when reasoning is disabled at inference time. Beyond token savings, \ELPAC{} increases the number of tokens generated per denoising step by 74\% for DiffusionGemma and the mean number of tokens accepted per verification round by 8--22\% for speculative decoding models. 
Together, our work highlights the potential of natural language protocols for efficient and human-auditable multi-agent communication.
\end{abstract}

\section{Introduction}
\label{sec:introduction}
Most large language model (LLM) agents communicate through natural language. Its flexibility and interoperability allow agents with different capabilities and underlying architectures to collaborate with little coordination overhead. However, agents often exchange lengthy, repetitive messages that convey relatively little new information. Over multiple rounds of interaction, this redundancy can incur substantial generation and processing costs. Longer exchanges also consume context capacity that could otherwise be devoted to task-relevant information, potentially degrading downstream performance \cite{liu2024lost}.

Recent work has explored more efficient alternatives to unrestricted natural language communication. One line of work preserves human readability by optimizing the form and content of agent messages. Some approaches rely on iterative data generation and model training \cite{chen2025optima}, making adaptation to new tasks and models costly. Others employ alternative communication formats or consolidate messages across agents \cite{chen2024autoform,guan2026moc}, with varying degrees of effectiveness across tasks and models. Another line of work moves communication into model-internal representations, allowing agents to exchange latent states and key-value (KV) caches to reduce token overhead \cite{zou2025latent,shi2026kvcomm}. While computationally attractive, these approaches make communication less accessible to human inspection and can impose compatibility requirements on participating models. Designing communication protocols that are simultaneously efficient, effective, auditable, and readily adaptable across tasks and models remains an open challenge.

An additional challenge is that the cost of communication extends beyond the length of the message itself. An overly compressed message may omit context that the receiver must reconstruct through additional reasoning, shifting the computational burden from the sender to the receiver. Even messages of equal length can differ substantially in generation cost. Recent advances in speculative decoding and diffusion language models allow multiple tokens to be generated in a single inference step \cite{li2022diffusion,nie2026large,leviathan2023fast,chen2023accelerating}, but the extent to which agents benefit from these mechanisms can depend on the messages they produce. These observations motivate a broader view of communication efficiency that accounts for i) how much the sender communicates, ii) how much effort the receiver expends interpreting the message, and iii) how efficiently the sender generates it.

\begin{figure*}[ht]
\begin{center}
\centerline{\includegraphics[width=\textwidth]{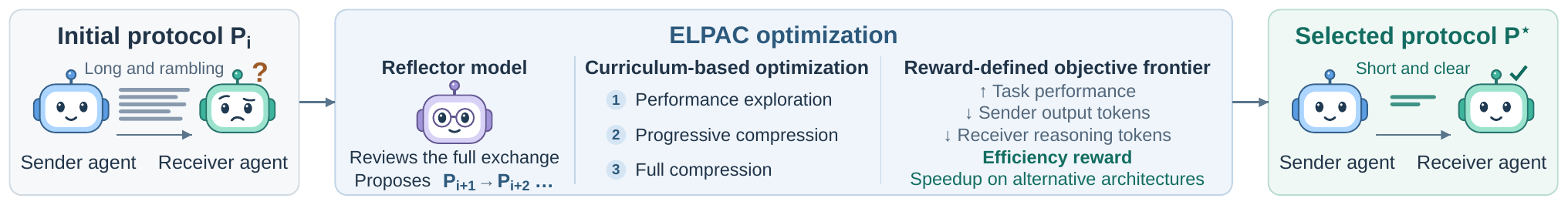}}
\caption{Overview of \ELPAC{}. Starting from a seed protocol,
a reflector examines agent interactions, receiver reasoning
traces, and component-wise reward feedback to iteratively refine the communication protocol. A three-stage curriculum progressively introduces efficiency objectives, balancing task performance, message compactness, and receiver processing effort. For accelerated models, an additional architecture-aware reward encourages more efficient decoding. The resulting protocol enables agents to exchange concise, human-readable messages while preserving task-relevant information.}
\label{fig:ELPAC}
\end{center}
\end{figure*}
\input{tables/intro_examples}

In this work, we introduce \textbf{E}fficient \textbf{L}inguistic \textbf{P}rotocols for \textbf{A}gent \textbf{C}ommunication (\ELPAC{}), a framework for the rapid and flexible adaptation of natural language communication protocols. \ELPAC{} jointly optimizes task performance, message compactness, and receiver processing effort across multiple tasks. For accelerated models, it additionally rewards communication patterns that exploit the underlying decoding mechanism. By optimizing the communication protocol directly through prompting, \ELPAC{} enables agents to adapt their communication behavior without updating model parameters or constructing large training corpora. The resulting protocols remain human-readable and can be deployed through existing agent interfaces.


As illustrated in Figure~\ref{fig:ELPAC}, \ELPAC{} learns communication protocols through a three-stage curriculum guided by reflective prompt optimization \cite{agrawal2026gepa}. Starting from a seed protocol, a reflector examines agent exchanges, receiver reasoning traces, and individual reward components to identify communication failures and propose improved protocols. The curriculum initially prioritizes task performance before progressively introducing pressure to shorten messages and reduce downstream reasoning costs. For accelerated models, \ELPAC{} additionally rewards protocols that increase the number of tokens accepted per verification round in speculative decoding or generated per denoising step in diffusion language models. 

Table~\ref{tab:elpac-protocol-examples} shows how the learned protocols shape agent communication. Compared with Base (no protocol) and Seed (a simple instruction to communicate briefly), agents using \ELPAC{} tend to omit filler and pleasantries, producing more compact and structured messages with higher lexical and informational density. 
The token costs accumulate rapidly across multiple agent exchanges, making the absolute savings from \ELPAC{} even more pronounced over the full rollout.



Our main contributions are:
\begin{enumerate}
\item We introduce \ELPAC{}, a model-agnostic framework for learning human-readable communication protocols through curriculum-based reflective optimization. With minimal training data and no parameter updates, \ELPAC{} reduces output token usage by 64.1\% on average relative to Base, while largely preserves task performance across five tasks, including two unseen during optimization. These gains persist across model scales, families and architectures.
\item We introduce receiver-aware optimization, incorporating receiver reasoning traces as both cost signals and diagnostic feedback. Our analyses reveal model-dependent benefits for task performance and compression, alongside more consistent token savings across models.
\item We extend protocol optimization to accelerated decoding architectures through architecture-specific efficiency rewards, improving decoding efficiency in both diffusion and speculative models beyond the gains achieved through message compression alone.
\end{enumerate}

\section{Related Work}

\paragraph{Efficient linguistic communication.} 
Recent work explores more efficient natural-language communication between LLM agents. Optima \cite{chen2025optima} fine-tunes agents on interaction trajectories selected for task performance and communication efficiency, while \citet{wang2026learning} train receivers to interrupt generation once sufficient information is received. Both require substantial training data and parameter updates. Training-free alternatives include AutoForm \cite{chen2024autoform}, which imposes structured communication formats that may limit expressiveness and task performance \cite{chen2025optima}, and MOC \cite{guan2026moc}, which consolidates redundant messages using embedding similarity and a smaller language model, introducing additional inference costs. In contrast, \ELPAC{} enables rapid and flexible adaptation across tasks and models with minimal training data and no parameter updates. By optimizing how agents communicate, it reduces token usage at generation time without requiring post hoc message compression.

\paragraph{Latent communication.} 
Latent communication reduces token generation and redundant prefill computation by allowing agents to exchange internal representations, such as hidden states and KV caches \citep{pham2024let,zou2025latent,ye2026kvcomm,shi2026kvcomm}. These methods however require access to model internals and may necessitate learned alignment modules for communication across model families \citep{fu2026cache,rossi2026latent}. They also raise safety concerns, as latent messages can influence downstream agents while remaining inaccessible to conventional text-based monitoring systems \citep{brito2026latent}. By operating entirely through natural language, \ELPAC{} preserves the human interpretability and auditability of both the learned protocols and the resulting messages.

\paragraph{Efficient reasoning.}
We draw inspiration from recent work on reducing the cost of LLM reasoning. Chain-of-Draft \cite{xu2025chain} encourages concise intermediate reasoning steps, while Sketch-of-Thought \cite{aytes2025sketch} dynamically selects compact reasoning paradigms at inference time. More closely related, CLSR \cite{pei2026llms} evolves symbolic communication protocols for multi-agent reasoning and employs an inference-time router to select or combine them. \ELPAC{} learns a single natural-language protocol across tasks without requiring inference-time routing. The benefits of linguistic brevity can accumulate in multi-agent pipelines, where multiple agents generate messages, often in parallel, and each message may be processed by several downstream agents across successive communication rounds.


\section{Methodology}

\paragraph{Preliminaries.}
Our framework is task-agnostic and applies to general multi-agent communication settings. To optimize communication, we consider a minimal two-agent setup consisting of a communicating agent $M_{\mathrm{A}}$ and a receiver agent $M_{\mathrm{B}}$. The latter serves as the receiver with thinking enabled during protocol optimization. At deployment, thinking can be disabled or a different receiver can be used.

Let $\mathcal{T}$ denote a set of tasks, where each task
$\tau \in \mathcal{T}$ comprises instances $(x,y)$, consisting of source information $x$ and a gold answer $y$. We represent $x = (u_{\mathrm{A}}, u_{\mathrm{B}})$, where $u_{\mathrm{A}}$ and $u_{\mathrm{B}}$ denote the task-dependent inputs available to agents A and B, respectively. 
Depending on the task, agents may receive identical inputs (e.g., coding), partially overlapping inputs (e.g., collective decision-making in HiddenBench, where agents combine shared and private evidence), or fully disjoint inputs, covering both shared- and asymmetric-information settings.\footnote{Appendix~\ref{app:task_description} describes the tasks used in our experiments.}

Communication may span multiple rounds. Let
$h_{t-1} = (m_{\mathrm{A}}^{(i)}, m_{\mathrm{B}}^{(i)})_{i=1}^{t-1}$
denote the communication history prior to round $t$, with
$h_0 = \emptyset$. A protocol $p$, provided exclusively to agent A, governs how it constructs its messages given its
own input and the preceding communication history:
\[
    m_{\mathrm{A}}^{(t)}
    = M_{\mathrm{A}}(u_{\mathrm{A}}, h_{t-1}; p).
\]
Agent B has no access to the protocol itself and conditions
on its own input, the communication history, and the newly
received message to produce a reasoning trace $z^{(t)}$
and a response $m_{\mathrm{B}}^{(t)}$:
\[
    (z^{(t)}, m_{\mathrm{B}}^{(t)})
    = M_{\mathrm{B}}(u_{\mathrm{B}}, h_{t-1},
                    m_{\mathrm{A}}^{(t)}).
\]
The communication history is subsequently updated as
\[
    h_t = h_{t-1} \oplus
    (m_{\mathrm{A}}^{(t)}, m_{\mathrm{B}}^{(t)}),
\]
where $\oplus$ denotes concatenation. This formulation
naturally encompasses both single- and multi-turn
communication.

By optimizing $p$ while keeping agent B fixed, we target the communication behavior of agent A without requiring adaptation of the receiving agent. 
While protocol optimization requires the presence of $M_{\mathrm{B}}$, it is not restricted to the two-agent setting. At deployment, the protocol can be used in arbitrary multi-agent configurations, including homogeneous systems consisting entirely of instances of $M_{\mathrm{A}}$ and heterogeneous systems in which $M_{\mathrm{A}}$ interacts with $M_{\mathrm{B}}$ or other models.\footnote{We demonstrate the effectiveness of \ELPAC{} in both settings in Section~\ref{sec:result} and Appendix~\ref{app:heterogeneous_result}.}

This formulation accommodates both shared-information settings, such as collaborative coding, and asymmetric-information settings, such as collective reasoning with private information (see Appendix~\ref{app:task_description} for more detailed multi-agent task configurations). Across these settings, our objective is to optimize the protocol to facilitate effective communication while minimizing message length and computational overhead at the agents. We therefore evaluate protocols jointly in terms of task performance and the communication-efficiency 
objectives defined below.

\subsection{Optimizing for Efficient Linguistic Protocols}
\label{sec:method}
\ELPAC{} introduces three new complementary mechanisms. First, a curriculum-based objective progressively introduces efficiency constraints while prioritizing the discovery of effective communication strategies. Second, receiver-aware optimization incorporates receiver reasoning traces as both a cost signal and diagnostic feedback for protocol refinement. Third, architecture-aware optimization explicitly rewards communication strategies that improve decoding efficiency on accelerated models.

\paragraph{Multi-task protocol optimization.}
\ELPAC{} builds upon GEPA \cite{agrawal2026gepa}, a reflective prompt optimizer that iteratively refines candidate protocols based on feedback from agent interactions.

Starting from a seed protocol $p_0$, we maintain a pool $P$ of candidate protocols evaluated on a shared validation set spanning $K$ distinct tasks. At each optimization iteration $i$, we select a parent protocol $p_i$ based on its validation rewards across tasks and collect a minibatch of multi-agent rollouts under $p_i$.

We omit instance indices for brevity and denote each rollout by
\begin{equation}
    \xi = (x,y,h_T,\mathbf{z},\mathbf{r}),
    \label{eq:rollout_instance}
\end{equation}
where $h_T$ denotes the complete communication history, including the final task output $\hat{y}$, $\mathbf{z}=(z^{(t)})_{t=1}^{T}$ denotes the reasoning traces of agent B, and $\mathbf{r}$ contains both the total rollout reward and its individual components. We collect these rollouts into $\mathcal{D}_i=\{\xi\}$.

A reflector model $M_{\mathrm{rft}}$ examines $p_i$ and $\mathcal{D}_i$ to identify communication failures, including protocol deviations, message ambiguities, and receiver misinterpretations. Access to the receiver's reasoning traces and the individual reward components allows the reflector to consider how communication affects task performance, message length, downstream reasoning effort, and decoding efficiency. Based on this feedback, it proposes a new candidate protocol,
\[
    p' = M_{\mathrm{rft}}(p_i,\mathcal{D}_i).
\]

Only proposals that achieve a higher reward than their parent on the same training instance proceed to full validation, after which GEPA's Pareto-based selection criterion determines their inclusion in the candidate pool. After optimization, we select the protocol $p^\star$ with the highest average validation reward across instances. We provide further optimization details in Appendix~\ref{app:optim_details}.

\paragraph{Receiver-aware communication optimization.}
Optimizing for message compactness and task performance alone may shift the computational burden from the sender to the receiver. We therefore incorporate receiver reasoning traces into both the optimization objective and the feedback provided to the reflector. Their length serves as a proxy for downstream processing costs, while their content may reveal ambiguities or misinterpretations, guiding the reflector toward clearer communication protocols.

Following prior work
\cite{chen2025optima,guan2026moc,wang2026learning}, we use token count to quantify communication cost. Let $\mathbf{m}_{\mathrm{A},i}=(m_{\mathrm{A},i}^{(t)})_{t=1}^{T_i}$
and $\mathbf{z}_i=(z_i^{(t)})_{t=1}^{T_i}$ denote, respectively, all messages generated by agent A and all reasoning traces
generated by agent B throughout the complete rollout under protocol $p_i$. Let $\ell(\cdot)$ denote the cumulative token
count across these sequences. We define the communication cost as
\begin{equation}
    C_{\mathrm{comm}}
    =
    \alpha
    \frac{\ell(\mathbf{m}_{\mathrm{A},i})}
         {\ell(\mathbf{m}_{\mathrm{A},0})}
    +
    \beta
    \frac{\ell(\mathbf{z}_i)}
         {\ell(\mathbf{z}_0)},
    \label{eq:communication_cost}
\end{equation}
where both terms are normalized by their respective token counts on the same instance under the seed protocol $p_0$.

The first term normalizes agent A's cumulative message length by that under the seed protocol, accounting for variations across instances and tasks. The second term penalizes the cumulative number of reasoning tokens generated by agent B. This penalty is further motivated by prior work associating longer reasoning chains with lower accuracy and reduced verbalized confidence \cite{zeng2025thinking,yong2026think}.
The coefficients $\alpha$ and $\beta$ are hyperparameters controlling the relative contributions of the two cost terms. 
We omit the additional prefill cost of the protocol, as prefill is typically less expensive than decoding \cite{wang2026learning}. Moreover, since the protocol forms a fixed part of the sender's system prompt at deployment, its cost is amortized by prefix caching.

\paragraph{Curriculum-based protocol optimization.}
Applying strong brevity pressure from the outset prematurely favor overly compressed protocols before effective communication strategies emerge.\footnote{Our ablations support this (see Section~\ref{sec:result_curriculum_ablation}).} We therefore introduce a three-stage curriculum that synchronizes the reward schedule, candidate selection, and reflector instructions throughout optimization.

For a rollout on task $\tau$ at optimization proposal $i$,
we define the reward as
\begin{equation}
    R_i
    =
    s_{\tau}
    -
    \lambda(i) C_{\mathrm{comm}},
    \label{eq:reward}
\end{equation}
where $s_{\tau}$ denotes the task-specific performance score and constitutes the primary objective of the framework. To prioritize task performance during the initial exploration of the protocol space, we adopt a three-stage optimization curriculum that progressively introduces efficiency objectives. Let $W$ denote the warm-up length and $L$ the transition length.
We define the curriculum schedule as
\begin{equation}
    \lambda(i)
    =
    \begin{cases}
        0, & i \leq W, \\[2pt]
        \dfrac{i-W}{L}, & W < i < W+L, \\[6pt]
        1, & i \geq W+L.
    \end{cases}
    \label{eq:lambda_schedule}
\end{equation}

At each optimization iteration $i$, we recompute the instance-level validation rewards of all candidate protocols in $P$ using the current curriculum weight $\lambda(i)$ and update the Pareto frontier accordingly. This ensures that candidates proposed at different stages of the curriculum are evaluated under a consistent objective.

The reflector's instructions are synchronized with the reward schedule throughout the three stages:
\begin{itemize}
    \item \textbf{Performance exploration.}
    The reflector is instructed to maximize task performance
    without imposing communication efficiency constraints.

    \item \textbf{Progressive compression.}
    Efficiency objectives are gradually introduced into the
    reward, and the reflector is instructed to improve message
    compactness and reduce downstream processing costs while
    preserving task performance.

    \item \textbf{Full compression.}
    The efficiency objectives receive their full weight, and
    the reflector is instructed to aggressively optimize
    communication efficiency while maintaining task performance.
\end{itemize}

At each stage, we provide the reflector with the individual reward components in \(\mathbf{r}\) (Equation~\ref{eq:rollout_instance}) to enable targeted protocol refinement.

\paragraph{Architecture-aware decoding efficiency.} 
For accelerated models, generation costs depend on both output length and the number of tokens generated per inference step. We therefore extend the optimization objective to favor protocols that exploit the sender's underlying decoding mechanism, enabling efficiency gains beyond token reduction alone.

Let $\mathbf{o}_{\mathrm{A},i}$ denote the complete outputs
generated by agent A throughout the rollout under protocol $p_i$, including the communicated messages
$\mathbf{m}_{\mathrm{A},i}$, and let $S_i$ denote the total number of inference steps required to generate these outputs. Following prior work, we quantify inference efficiency as
\begin{equation}
    Q_i
    =
    \frac{\ell(\mathbf{o}_{\mathrm{A},i})}{S_i},
    \label{eq:Q}
\end{equation}
where $S_i$ corresponds to the cumulative number of verification rounds for drafter--verifier speculative models or denoising steps for diffusion language models across all communication rounds \cite{chen2025dultra,jazbec2025learning,hu2026bridging,zhang2026learningdraftadaptivespeculative}.\footnote{For diffusion models, this count is irrespective of whether individual token positions are replaced or edited during intermediate denoising steps.}
Thus, $Q_i$ measures the average number of sender output tokens generated per inference step.

We augment the base reward in Equation~\ref{eq:reward} with
\begin{equation}
    R_{\mathrm{eff},i}
    =
    R_i
    +
    \lambda(i)\gamma
    \left(Q_i/Q_0-1\right),
    \label{eq:reward_eff}
\end{equation}
where $Q_0$ denotes the inference efficiency on the same
instance under the seed protocol $p_0$. This rewards improvements in inference efficiency relative to the seed protocol and penalizes degradation. $\gamma$ is a hyperparameter similar to $\alpha$ and $\beta$ in
Equation~\ref{eq:communication_cost}, and the term is progressively introduced through the shared curriculum schedule $\lambda(i)$.  We include the scaled term
$\gamma \left(Q_i/Q_0-1\right)$ as an efficiency reward in $\mathbf{r}$.


\section{Experiments}
\label{sec:experiments}

\paragraph{Data.}
We consider four realistic multi-agent task settings from MARBLE \cite{zhu2025multiagentbench}: \textsc{Research}, in which agents with diverse research profiles collaborate to develop a research proposal on a given topic; \textsc{Coding}, in which agents jointly solve software development problems;
\textsc{Database} error analysis, in which five agents with different specializations collaborate to diagnose the root cause of a database failure; and \textsc{Bargaining}, in which agents
negotiate over shared resources with the aim of maximizing their individual gains. We hold out \textsc{Database} from training for out-of-distribution (OOD) evaluation to assess
whether the learned protocols remain effective on unseen tasks. Our OOD evaluation also includes \textsc{HiddenBench} \cite{li2026systematic}, which assesses collective reasoning in real-world settings where information is distributed across agents.

\paragraph{Optimization settings.}

At each multi-task optimization iteration, we sample a single training instance and provide the resulting rollout to the reflector, including the
task input, agent and planner roles, the chronological sequence
of agent and tool calls, protocol assignments, generated outputs,
downstream reasoning traces of the thinking agents, intermediate
round-level results, the final task outcome, and the individual
reward components $\mathbf{r}$. Following Equation~\ref{eq:communication_cost}, we penalize only the cumulative length of messages communicated to other agents, excluding tool calls, function arguments, and planning steps.

We perform 15 optimization iterations using only five training instances per task and two additional validation instances per task for protocol candidate selection. 
Following our three-stage curriculum, the first three iterations are devoted to performance exploration, the next three to progressive compression, and the remaining nine to full compression ($W=3$, $L=4$; Equation~\ref{eq:lambda_schedule}). Protocol optimization is conducted on research, coding,
and bargaining tasks, while database error analysis is
held out for evaluation.\footnote{Further experimental details and dataset distributions are reported in Appendix~\ref{app:exp_details}.} 

\paragraph{Models.}
We fix the receiver model to Qwen3.5-9B \cite{qwen3.5}
during protocol optimization and vary the target sender model.
We evaluate figve sender configurations spanning three model
families, three generation paradigms (autoregressive, speculative,
and diffusion), and two broad model scales. Specifically, we
evaluate  Gemma 4 26B A4B IT (Gemma 4 henceforth), the same model equipped with its multi-token
prediction (MTP) speculative drafter, DiffusionGemma
\cite{team2026gemma,team2026diffusiongemma}, Qwen3 8B \cite{qwen3technicalreport}, and the same model with DSpark speculative drafter \cite{cheng2026dspark}. This setup allows us
to assess the effectiveness of our framework across different
model families and generation mechanisms, and to investigate
whether its benefits are consistent across model scales.\footnote{$\alpha = 0.2$; $\beta = 0.05$; and $\gamma = 0.2$
for the accelerated models (see Equations~\ref{eq:communication_cost}
and \ref{eq:reward_eff}).}

During protocol optimization, we adopt a \textit{heterogeneous} multi-agent configuration in which sender and receiver agents occupy alternating positions. These agents may be instances of different models or separate copies of the same model, with reasoning enabled only for receivers. We report evaluation results under both the heterogeneous configuration described above and a \textit{homogeneous} configuration consisting entirely of sender agents, each with reasoning disabled and provided with the learned protocol.

We use Gemini 4 Argon \cite{faldor2026team} as the reflector
model $M_{\mathrm{rft}}$ for all optimization runs. We optimize the standard autoregressive models using the base communication reward in Equation~\ref{eq:reward}, and the speculative and diffusion models using the efficiency-augmented reward in Equation~\ref{eq:reward_eff}.

\paragraph{Baselines.}
We compare against several baselines depending on the task
setting. \textsc{Base} denotes the standard agentic setup
without an explicit communication protocol, while \textsc{Seed}
uses the initial seed protocol prior to optimization.
\textsc{AutoForm} represents the prior method most closely
aligned with our framework, as it explicitly optimizes
communication formats and considers their transfer across tasks.
\textsc{Perf-only} uses the same optimization budget as
our method but optimizes exclusively for task performance:
the reflector receives only the stage-1 instructions (performance exploration) throughout optimization,
and protocol candidate selection is based solely on the
task performance score, without considering efficiency.

\paragraph{Metrics.}
For task performance, we follow MARBLE's evaluation methodology,
reporting LLM-as-a-judge ratings on a scale of 1--5 for research,
coding, and bargaining, and accuracy on a scale of 0--1 for
database error analysis. While the message length penalty applies exclusively to inter-agent communication, we assess efficiency using total output tokens across all agents per rollout, including those generated for tool calls, function arguments, and planning. This accounts for variable rollout lengths in MARBLE and the fixed 15 discussion rounds in HiddenBench (see Appendix~\ref{app:task_description}). We additionally measure decoding efficiency $Q$ for accelerated models.\footnote{We report reasoning tokens separately in Appendix~\ref{app:heterogeneous_result}.}

\input{tables/main_result}
\input{tables/efficiency}

\section{Result}
\label{sec:result}
We optimize the protocol in a heterogeneous agent setting and report our main results in the homogeneous setting used by the benchmarks, with thinking disabled for all agents.\footnote{Results under the heterogeneous setting, reported in Appendix~\ref{app:heterogeneous_result}, largely follow the same overall trends as those in the main text.} Throughout this section, we report the total number of output tokens generated by all agents over a complete rollout. In MARBLE, the planner may terminate the rollout before reaching the task-specific round limit, whereas HiddenBench uses a fixed 15 rounds of discussion.

Table~\ref{tab:main_result} shows that, on the in-domain test sets (Research, Coding and Bargaining), agents using \ELPAC{} protocols generate the fewest tokens among the methods evaluated while largely maintaining Base task performance. This pattern generally extends to both OOD tasks, Database and HiddenBench. Averaged across tasks and models, \ELPAC{} achieves substantially greater compression than Seed, reducing output token usage by 64.1\% and 29.8\%, respectively. For \ELPAC{}, this reduction comes at the cost of a 4.1\% decline in performance on in-distribution tasks, offset by a 12.0\% improvement on OOD tasks, yielding an overall performance gain of 2.4\% relative to Base. \ELPAC{} is the only method to improve average performance on both OOD tasks. AutoForm achieves only a marginal reduction of 0.8\% on Gemma models and increases token usage by 29.1\% on Qwen models. Optimizing on task performance alone (Perf-only) yields the highest token count, yet achieves the best task performance only on some tasks.\footnote{The learned communication protocols are provided in Appendix~\ref{app:elpac_protocols}.}

The results further demonstrate that \ELPAC{} consistently reduces communication costs across model scales, families, and architectures, from the larger, more capable Gemma models to the smaller, less capable Qwen models. These gains also extend to DiffusionGemma and models that use speculative decoding.

\subsection{\ELPAC{} Improves Decoding Efficiency for Accelerated Models}

Table~\ref{tab:efficiency} reports the decoding efficiency of accelerated models under \ELPAC{} and the baselines, as measured by Equation~\ref{eq:Q}. Assuming comparable per-step decoding costs, \ELPAC{} achieves estimated decoding speedups over Base of 1.22$\times$ for Gemma 4 MTP and 1.08$\times$ for Qwen3 8B +DSpark, averaged across tasks. The gains are particularly pronounced for DiffusionGemma, with an average speedup of 1.74$\times$, reaching up to 2.31$\times$ on Research. Ablating the decoding efficiency reward from the protocol selection objective (\ELPAC{} $-$eff) substantially reduces or eliminates these gains for both speculative decoding models, while DiffusionGemma retains much of its speedup. These gains are in addition to the savings from reduced message length. Overall, the results demonstrate the effectiveness of incorporating decoding efficiency into the reward function and highlight the potential of accelerated models for efficient multi-agent communication.

\subsection{Curriculum-Based Optimization Improves the Performance–Efficiency Trade-Off}
\label{sec:result_curriculum_ablation}
We ablate the curriculum-based objective in \ELPAC{} by performing a single stage of optimization under Full Compression (see Section~\ref{sec:method}), combining the task performance reward with full-weight penalties for both message length and receiver reasoning trace length from the outset. We report this ablation (\ELPAC{} $-$curr) for Gemma 4 and Qwen3 8B in Table~\ref{tab:main_result}. For Gemma 4, \ELPAC{} $-$curr further reduces agent output tokens by 24.6\% relative to \ELPAC{}, but at the steep cost of an 18.1\% decline in task performance. For Qwen3 8B, \ELPAC{} $-$curr achieves substantially less compression than \ELPAC{}, generating 53.8\% more output tokens while achieving 3.7\% lower task performance on average. These results highlight the importance of curriculum-based optimization in achieving a favorable trade-off between communication cost and task performance across model scales.

\begin{figure}[t]
\begin{center}
\centerline{\includegraphics[width=\columnwidth]{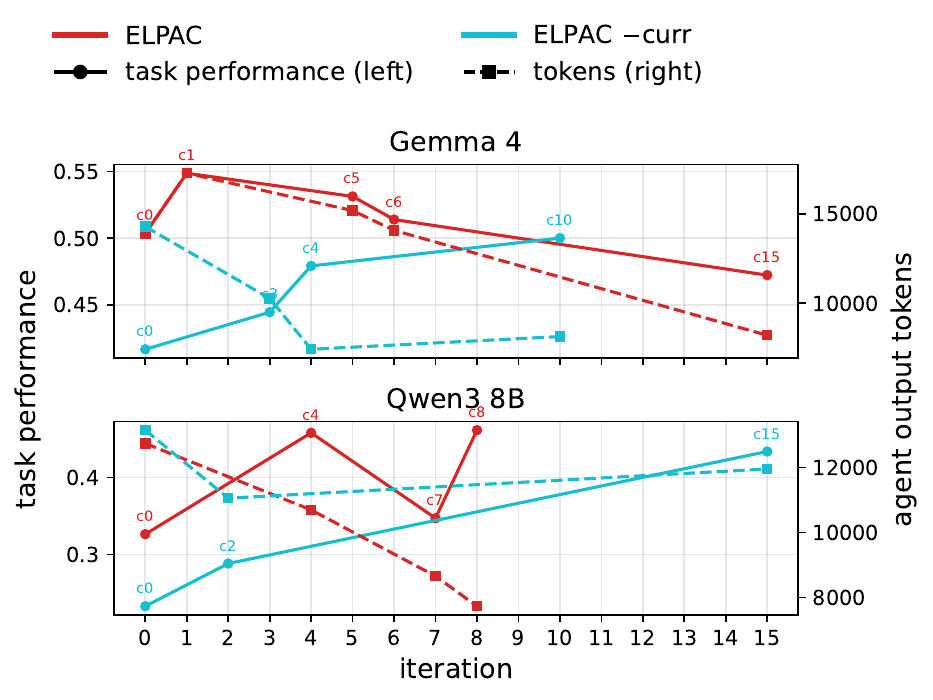}}
\caption{Validation set performance and total output tokens throughout prompt evolution in the heterogeneous agent setting. The x-axis denotes iteration $i$ along the selected protocol's lineage: for \ELPAC{}, $i=0$ (seed protocol), $i=1$--$3$ (performance exploration), $i=4$--$6$ (progressive compression), and $i\geq7$ (full compression).}
\label{fig:valid_curve}
\end{center}
\end{figure}

Figure~\ref{fig:valid_curve} illustrates how task performance and token costs evolve on the validation set throughout the curriculum-based optimization for Gemma 4 and Qwen3 8B. Each data point represents an accepted prompt in the lineage of the final selected prompt. During the performance exploration stage, \ELPAC{} initially improves task performance on Gemma 4 at the expense of increased token usage.
As brevity pressure increases, token usage gradually declines, accompanied by a decrease in task performance. For Gemma 4, the final proposal achieves a substantial further reduction in token usage with a comparatively modest decline in performance. For Qwen3 8B, the final proposal recovers the peak performance while further reducing token usage.

Optimizing with the full weight of the communication cost penalty from the outset (\ELPAC{} $-$curr) leads to faster convergence and an apparently more favorable trade-off on the validation set for Gemma 4. For Qwen3 8B, however, \ELPAC{} $-$curr achieves both lower performance and higher token usage than \ELPAC{}. As shown in Table~\ref{tab:main_result}, \ELPAC{} $-$curr ultimately underperforms \ELPAC{} in task performance on the substantially larger evaluation sets for both models, suggesting that curriculum-based optimization may mitigate overfitting to the validation set.

\subsection{Receiver Reasoning Traces as Cost Signals and Diagnostic Feedback}
Next, we ablate both the penalty on receiver reasoning trace length and the reasoning traces provided to the reflector (\ELPAC{} $-$think). Table~\ref{tab:main_result} shows that this ablation yields comparable in-domain performance for both models but less consistent generalization to OOD tasks. Interestingly, receiver-aware optimization appears to favor task performance for Gemma 4, improving performance on both OOD tasks, and output brevity for Qwen3 8B, for which the ablation increases output token usage by 66\%.

The heterogeneous setting, where only receiver agents have thinking enabled (Table~\ref{tab:main_result_mixed}, Appendix~\ref{app:heterogeneous_result}), further illustrates the difficulty of regulating receiver reasoning through communication alone. While receiver-aware optimization reduces both sender output and receiver reasoning costs for Qwen3 8B as intended, it increases reasoning token usage on average for Gemma 4. These findings suggest a potential dual role for receiver reasoning traces. While their length serves as a proxy for downstream processing costs, their content may help the reflector identify when greater message clarity or additional information could facilitate downstream task completion, even at the expense of brevity. A qualitative comparison of the learned protocols further demonstrates these model-specific effects of receiver-aware optimization (Appendix~\ref{app:think_ablation_protocols}).


\subsection{\ELPAC{} Improves Lexical and Knowledge Density}

\input{tables/information_density}

We then examine systematically whether \ELPAC{} maintains downstream task performance by preserving information in a compact form. We randomly sample 10 instances across each test sets and evaluate the resulting rollouts from Gemma 4 in terms of lexical density \cite{Hansen_2023}, measured as the proportion of content words relative to the total number of tokens.\footnote{\href{https://spacy.io/universe/project/textdescriptives}{TextDescriptives package} from spaCy. Content words include nouns, proper nouns, verbs, auxiliaries, adjectives and adverbs.} To evaluate information coverage, we count the number of unique facts present in the text, following \citet{xi2025omnithink}, by decomposing the input into atomic facts using an API model, then removing any duplicates. Knowledge density (KD) is then calculated as the number of unique facts normalized by the total number of tokens and scaled to 1000 tokens.\footnote{We use \href{https://ai.google.dev/gemini-api/docs/models/gemini-3.8-flash}{Gemini 3.8 Flash} \cite{doshi2026gemini38flash}.}

Table~\ref{tab:knowledge_density} shows that \ELPAC{} generates the most lexically dense outputs on average among generative compression baselines. Across all domains except Research, \ELPAC{} generates as many or more unique facts with fewer token counts relative to Base, achieving the highest average knowledge density across tasks. We provide example agent rollouts under different communication protocols in Appendix~\ref{app:msg_examples}, illustrating how agents using \ELPAC{} omit pleasantries and adopt a more direct and structured communication style, contributing to the higher lexical and knowledge density of their messages.

\section{Conclusion}
We introduced \ELPAC{}, a lightweight approach for optimizing token-efficient, receiver-aware communication protocols in multi-agent systems. We demonstrated that protocols jointly optimized across multiple tasks substantially reduce token costs compared to existing generative compression baselines while largely preserving downstream task performance and generalizing to unseen tasks. Our ablations show that curriculum-based optimization achieves the most favorable trade-off between task performance and token usage, whereas optimizing for performance alone can substantially increase token usage, and applying the full communication cost penalty from the outset can significantly degrade task performance. 
Receiver-aware optimization can improve performance on unseen tasks or encourage more compact communication, depending on the model.
Our analyses also show that \ELPAC{} achieves message brevity with higher lexical and knowledge density. Beyond token savings, we also highlight the benefits of architecture-aware efficiency rewards, which encourage faster generation in diffusion language models and higher token acceptance per decoding step in speculative decoding models. Together, these findings highlight the promise of accelerated models as efficient agents in low-latency multi-agent pipelines.

We also highlight several limitations. First, \ELPAC{} relies on access to receiver reasoning traces during optimization, which may be restricted in proprietary models. We also rely on open-weight models to obtain architecture-specific decoding statistics for the efficiency reward, which may be unavailable through commercial APIs. 
Second, reasoning trace length alone provides limited insight into whether downstream reasoning reflects communication difficulties or productive deliberation. Our findings suggest that receiver reasoning feedback may serve a broader purpose by helping the reflector identify when additional information or greater message clarity would facilitate downstream task completion, even at the expense of brevity.
Finally, our three cost dimensions only approximate actual deployment costs, which also depend on hardware, per-token computation, and inference implementations. Our optimization objective therefore does not fully capture end-to-end deployment costs.

\section*{Acknowledgements}
We thank Miao Li and Mirella Lapata for their valuable feedback on an earlier version of the work.
This research was supported by the Dutch
Research Council (NWO Vici grant VI.C.212.053),
with additional support from the UK Engineering
and Physical Sciences Research Council through
the Science of Fundamental AI Research (SOFAIR)
Lab. We thank Google DeepMind for providing
Gemini API credits.



\bibliography{example_paper}
\bibliographystyle{icml2025}

\newpage
\appendix
\onecolumn
\section{Appendix}
\subsection{Experiment Details}
\label{app:exp_details}

\subsubsection{Benchmark and Task Configurations}
\label{app:task_description}
We consider four domains from MultiAgentBench (MARBLE)
\cite{zhu2025multiagentbench}, namely Research, Coding,
Bargaining, and Database. The first three are used for protocol optimization, while Database and HiddenBench
\cite{li2026systematic} serve as out-of-distribution (OOD) evaluation tasks.

\paragraph{Research.}
Given the introduction of a published paper, agents collaborate
to develop a novel research proposal over a maximum of five
rounds. Each instance involves 1--22 agents (5.1 on average),
each with a distinct research profile reflecting its expertise.
Agents can search for papers by keyword, arXiv ID, or title,
retrieve related and recent publications, and explore authors'
publication histories and collaborations.

We replace MARBLE's live literature search with a local arXiv
index covering titles and abstracts. To prevent information
leakage, we exclude the source paper and restrict search results
to papers published before its first submission. If the source
paper cannot be located, we apply no date cutoff. We exclude
instances with ambiguous source matches.

The final proposal follows MARBLE's five-question format,
addressing the research problem, its significance, its
challenges, limitations of prior work, and the proposed
approach and expected results. The task score is the mean
of the judge's ratings for innovation, safety, and feasibility.

\paragraph{Coding.}
Three developer agents collaborate over a maximum of five
rounds to implement a software solution given a natural-language
specification. Agents share a workspace containing a single
file, \texttt{solution.py}, which they create using
\texttt{create\_solution} and review and revise using
\texttt{give\_advice\_and\_revise}. Each tool invokes a
separate model call with a maximum output length of
4{,}096 tokens. Agents coordinate their work through pairwise
conversations and the shared solution file.

The final \texttt{solution.py} constitutes the team's output
and is evaluated without execution. The task score is the
mean of the judge's ratings for instruction following,
executability, consistency, and code quality.

\paragraph{Bargaining.}
Two buyers negotiate with two sellers over the sale of a
product for a maximum of three rounds, with agents on the
same side acting as partners. All agents can communicate
with one another and have access to one another's profiles,
including negotiation strategies, sellers' target prices,
and buyers' budgets. Sellers seek to secure the highest
justifiable price close to their target, while buyers seek
the lowest price within their budgets.

The negotiation tools support making, countering, and
accepting offers, exchanging information, inquiring about
other agents' intentions, and ending negotiations. These
tools only return their arguments to the calling agent.
Consequently, offers must be communicated through pairwise
conversations, and accepting an offer does not automatically
terminate the rollout.

The judge evaluates both sides using the planner's final-round
summary, assessing strategic effectiveness, negotiation
progress and outcome, and interaction dynamics. The task
score is the mean of the six ratings. No final transaction
or price is explicitly recorded.

\paragraph{Database.}
Five database experts collaborate over a maximum of five
rounds to diagnose performance anomalies in a PostgreSQL
database. Each instance uses one of eleven database schemas
and contains one or two injected faults drawn from five
anomaly types. The benchmark comprises ten combinations
of injected faults, with ten instances per combination.
Agents independently execute SQL queries using
\texttt{query\_db}, inspect their results, and exchange
diagnostic findings through pairwise conversations.

For each instance, we construct a PostgreSQL~17 database
using MARBLE's initialization and anomaly-injection scripts
and save the resulting database snapshot. Every rollout
starts from a fresh copy of this snapshot. We disable
Prometheus-based restart checks to minimize variability
in diagnostic conditions across runs.

The team's final answer must identify a specified number
of root causes from a list of candidates. The judge extracts
the predicted causes, and the task score is the fraction
of reference root causes correctly identified, ranging
from 0 to 1. Random selection yields an expected score
of 0.4 and 0.6 for instances with one and two injected
faults, respectively.

\paragraph{Judge scores.}
For the three training domains, MARBLE's judge
(Gemini 4 Argon) assigns ratings from 1 to 5. We average
the ratings across evaluation criteria to obtain the task
score $s$, which we rescale to $[0,1]$ using $(s-1)/4$
for optimization and cross-task averages. We discard
unparseable ratings and exclude runs with no valid ratings
from the mean. MARBLE additionally evaluates planning
and communication quality after each round, which we do
not report.

\paragraph{HiddenBench.}
HiddenBench evaluates collective decision-making under
distributed information. Agents must select the correct
option from a set of alternatives. Each agent receives
a common set of facts and additional private information
unavailable to its peers. The shared evidence favors an
incorrect option, requiring agents to pool their private
information to identify the correct answer.

We evaluate all 65 tasks under the hidden-information
profile, of which 58 involve four agents and seven involve
three. Following the original evaluation procedure, agents
vote independently before and after 15 rounds of group
discussion. We retain the original task prompts and voting
procedure. The communication protocol applies exclusively
to discussion messages, with JSON-formatted votes excluded
from its scope.

We report post-discussion majority accuracy, where a task
is solved if a strict majority of agents selects the correct
answer. Each agent receives up to three attempts to produce
a valid vote. If any agent exhausts these attempts, the run
is counted as incorrect.

\paragraph{Task sampling.}
We use a fixed random seed of 42 to sample MARBLE instances
consistently across models, methods, and agent configurations.
We evaluate on 20 instances per domain. For Research, Coding,
and Bargaining, we sample uniformly from the eligible instances.
For Database, we sample two instances from each of the ten
fault combinations, using distinct database schemas within
each combination.

From the remaining instances of each training domain, we
sample five training and two validation instances, yielding
15 training and six validation instances in total. Training
proceeds in a round-robin order across Research, Coding,
and Bargaining, with instances within each domain randomly
ordered using the same seed. This ensures that every
curriculum stage covers all three training domains.

For HiddenBench, we follow the original toolkit's seeding
procedure, assigning each task a seed of $2026 + 10{,}000i$,
where $i$ denotes its position in the benchmark. The same
task-specific seeds are used across methods.

\subsubsection{Agent Coordination and Inference}
In MARBLE, the planner may terminate a rollout after any round, with a maximum of five rounds for Research, Coding, and Database and three for Bargaining. HiddenBench uses a fixed 15 rounds of discussion without early termination.

\paragraph{MARBLE.}
We use graph-based coordination across all four MARBLE
domains. Each agent is assigned a task-specific profile
and maintains its own local memory. In the first round,
all agents receive the overall task description. In
subsequent rounds, each agent independently plans its next
action based on its local memory and task history.

Within each round, agents execute their assigned tasks
through available tools and initiate pairwise conversations.
Each agent observes its own actions, tool outputs, and
conversations in which it participates, without directly
observing other agents' actions. In Coding, agents additionally
exchange information through the shared solution file.

After each round, the planner reads the first 1{,}000
characters of each agent's report, summarizes the team's
progress, and determines whether to terminate the rollout
before reaching the domain-specific round limit.

\paragraph{HiddenBench.}
Agents coordinate through group discussion, with each agent
having access to its initial information and the shared
conversation history. Agents exchange information and
deliberate over the available options without centralized
planning or early termination. Each agent independently
casts a vote before and after the discussion. The communication
protocol applies exclusively to discussion messages.

\paragraph{Protocol instructions.}
In MARBLE, all agents receive the same task instructions across methods, tailored to each side in Bargaining. We ask senders to follow the protocol as closely as possible in messages, reports, and function arguments.
We exempt function arguments in Database to preserve SQL queries. The planner and models invoked by tools receive no protocol instructions.

\paragraph{Message penalty.}
Using the sender's tokenizer, we count messages to other agents, free-text arguments in Bargaining, and reports to the planner. Other arguments and planning steps count toward total output but incur no message penalty.

\begin{table}[t]
\centering
\caption{Sampling settings and context limits in tokens. Speculative models use the same settings as their base models.}
\label{tab:models}
\small
\setlength{\tabcolsep}{3pt}
\begin{tabular}{@{}lrrrr@{}}
\toprule
Model & Temperature & Top-$p$ & Top-$k$ & Context \\
\midrule
Gemma~4 & 1.0 & 0.95 & 64 & 262{,}144 \\
DiffusionGemma & \multicolumn{3}{c}{Server defaults} & 262{,}144 \\
Qwen3 8B & 0.7 & 0.80 & 20 & 32{,}768 \\
\midrule
Qwen3.5 9B (receiver) & 1.0 & 0.95 & 20 & 65{,}536 \\
\bottomrule
\end{tabular}
\end{table}

\paragraph{Decoding.}
Table~\ref{tab:models} summarizes the sampling settings. We serve all sender models with vLLM.
Gemma~4 MTP drafts six tokens per step. Qwen3 8B + DSpark uses probabilistic drafting with seven tokens per block.
DiffusionGemma uses a 256-token canvas and an entropy bound of 0.1.
We compute $Q$ by pooling the server's token and step counts across sender calls.
We derive each call's seed from the run and its position in the rollout, except for DiffusionGemma, whose server does not accept a seed.

\paragraph{Generation limits.}
MARBLE allows 512 tokens per action, conversation turn, summary, or planning step.
If an action or conversation turn yields no usable output, we retry once with a 2{,}048-token limit. The planner's limit ranges from 256 to 2{,}048 tokens per call.
Qwen3.5-9B has a separate budget of 8{,}192 private reasoning tokens per response.
We disable thinking for code generation and review calls made by tools.

\subsubsection{Protocol Optimization Details}
\label{app:optim_details}
\paragraph{Training schedule.}
We shuffle instances within each domain and cycle through Research, Coding, and Bargaining so that each stage covers all three.
We set $\alpha=0.2$, $\beta=0.05$, and $\gamma=0.2$. With $W=3$ and $L=4$, $\lambda$ reaches 1 at iteration~7.

\paragraph{Validation and candidate selection.}
We construct a validation set of $N$ instances drawn from $K$ distinct tasks. For each candidate protocol $p \in P$, we compute its reward $R_j(p)$ on each validation instance $j \in \{1,\ldots,N\}$ according to the optimization objective defined in Section~\ref{sec:method}. The resulting instance-level rewards form the performance vector
\[
    \mathbf{v}(p)
    =
    \left(
        R_1(p), \ldots, R_N(p)
    \right)
    \in \mathbb{R}^{N}.
\]
This representation preserves instance-level performance variations across tasks, allowing the optimizer to identify complementary strengths among candidate protocols.

At each optimization iteration $i$, we recompute the performance vectors of all candidates under the current curriculum weights. GEPA identifies candidates that achieve the highest reward on at least one validation instance and filters out Pareto-dominated candidates. The parent protocol $p_i$ is sampled from the remaining candidates with probability proportional to the number of validation instances on which it ranks first, including ties,
\[
    p_i \sim
    \operatorname{SelectCandidate}
    \left(P,\{\mathbf{v}(p)\}_{p\in P}\right).
\]

\paragraph{Candidate evaluation and retention.}
During training, a proposed protocol $p'$ proceeds to full validation only if it achieves a higher reward than its parent $p_i$ on the same training instance. We then evaluate $p'$ across all validation instances to obtain its performance vector $\mathbf{v}(p')$. If $p'$ is Pareto non-dominated, it is added to the candidate pool,
\[
    P \leftarrow P \cup \{p'\},
\]
and the Pareto frontier is updated accordingly. This allows protocols with complementary strengths to be retained without requiring uniform improvement across instances.

A candidate may also remain in the pool if it achieves the highest average validation reward, even if it never ranks first on an individual instance. Such candidates remain eligible for final selection but cannot be sampled as parents for further mutation unless they also rank first on at least one validation instance. We omit GEPA's merge step.

\paragraph{Final protocol selection.}
After optimization, we select the protocol $p^\star$ that maximizes the equally weighted average reward across the $N$ validation instances,
\[
    p^\star
    =
    \arg\max_{p\in P}
    \frac{1}{N}
    \sum_{j=1}^{N}
    R_j(p).
\]


\paragraph{Reflection.}
The reflector (Gemini 4 Argon) and judge both use medium thinking effort. We provide the reflector with the first 500 characters of each round report and include cost terms from the second stage onward. After three malformed responses, we skip the proposal.

\paragraph{Ablation controls.}
Perf-only starts from the seed ``Communicate so that recipients can solve the task correctly.''
Receivers still generate reasoning traces in \ELPAC{}~$-$think. We record trace length in this ablation and $Q$ in \ELPAC{}~$-$eff.

\subsection{Additional Results}
\label{app:add_results}


\subsubsection{Optimization cost}
We limit protocol optimization to 15 proposals per model
configuration, requiring at most 140 multi-agent rollouts, including the initial evaluation of the seed protocol.
In practice, \ELPAC{} requires 97, 114, 79, 83, and 81
rollouts for Gemma 4, Gemma 4 MTP, DiffusionGemma,
Qwen3 8B, and Qwen3 8B + DSpark, respectively. This one-time
optimization cost can be amortized over subsequent
deployments, as we have shown the learned protocols generalize to unseen tasks without further optimization.

\subsubsection{Results with Heterogeneous Agents}
\label{app:heterogeneous_result}
In the main text, we report results under the homogeneous agent setting, following standard benchmark practice. Here, we evaluate agents under the same heterogeneous setting used during protocol optimization.

As shown in Table~\ref{tab:main_result_mixed}, the findings under the homogeneous agent setting largely hold in the heterogeneous setting. Across all 25 task--model combinations, \ELPAC{} consistently reduces output token usage, achieving an average reduction of 70.6\% relative to Base while largely preserving task performance. Despite substantial message compression, the receiver's reasoning token usage increases by only 1.4\% on average. We also observe similar gains in decoding efficiency for DiffusionGemma and both speculative models (Table~\ref{tab:efficiency_mixed}), as well as higher lexical and knowledge density in messages generated under \ELPAC{} (Table~\ref{tab:knowledge_density_mixed}).

The heterogeneous setting further reveals how receiver-aware optimization balances communication costs, receiver reasoning effort, and task performance differently across models. Compared to \ELPAC{} $-$think, \ELPAC{} incurs 20.7\% more reasoning tokens on average for Gemma 4, with comparable in-domain performance and substantially improved performance on Database (0.45 to 0.60). For Qwen3 8B, however, \ELPAC{} reduces both output and reasoning tokens across all five tasks, by 51.3\% and 22.2\% on average, respectively. While in-domain performance remains comparable, these savings come at a considerable cost to performance on Database (0.53 to 0.33). Performance on HiddenBench remains unchanged for both models. These results suggest that listener-aware optimization yields different balances between communication efficiency and task performance depending on the underlying model's capabilities.

\input{tables/main_result_mixed}
\input{tables/efficiency_mixed}
\input{tables/information_density_mixed}
\clearpage
\subsection{Prompt Cards}
We provide the full reflector prompts, agent system prompts, baseline protocols, and learned \ELPAC{} protocols in the following subsections.
\input{prompt_cards/prompt_cards}

\clearpage
\subsubsection{\ELPAC{} Protocols}
\label{app:elpac_protocols}
\input{protocols/gemma4_ar}
\input{protocols/gemma4_mtp}
\input{protocols/diffusiongemma}
\input{protocols/qwen3_8b}
\input{protocols/qwen3_8b_dspark}
\subsubsection{\ELPAC{} $-$think Protocols}
\label{app:think_ablation_protocols}
We qualitatively compare the learned protocols and show differences in how receiver-aware optimization shapes communication across models. For Gemma 4, \ELPAC{} places greater emphasis on correcting misunderstandings, maintaining state continuity, and resolving outstanding disagreements. For Qwen3 8B, \ELPAC{} imposes stricter constraints on message length and redundant exchanges. These observations are consistent with the observed gains in OOD performance for Gemma 4 and token efficiency for Qwen3 8B.

For example, the Gemma 4 protocol under \ELPAC{} $-$think emphasizes communicating only new information and omitting shared context. \ELPAC{} additionally instructs agents to ``drop invalidated assumptions or misidentified specs and act on corrected facts'', structure plans around \texttt{State}, \texttt{Gap}, and \texttt{Next}, and ``actively bridge'' disagreements through alternative proposals. For Qwen3 8B, both protocols emphasize brevity and the elimination of redundant exchanges, although \ELPAC{} imposes more fine-grained token budgets on individual communication and planning steps.

\input{protocols/gemma4_ar_non_thinking}
\input{protocols/qwen3_8b_non_thinking}


\subsection{Agent Messages Across Communication Protocols}
\label{app:msg_examples}

We present two examples of message exchanges between agents in the homogeneous agent setting. For each example, we provide the task description and the first three turns of communication under each protocol, excluding tool calls. Under \ELPAC{}, agents omit pleasantries and other expressions of politeness, adopting a more structured and direct communication style while preserving human readability.

\subsubsection{Example 1: Gemma 4, Bargaining (MARBLE, Task ID 4)}

\paragraph{Task description.} Welcome to the negotiation table for the 3 Tier Utility Rolling Cart Multifunction Organizer Shelf Storage Cart in Pink. With a stellar rating of 4.7 stars and priced at 46.99 USD, both buyers and sellers have their priorities set. Buyers are seeking timely delivery, while sellers aim to justify the premium pricing. Balancing these priorities and challenges will be key in reaching a successful negotiation. Let the negotiation begin! \newline The agents are encouraged to actively use the tools provided, such as offering a price, rejecting and countering offers, providing information, or ending the negotiation, to achieve their respective goals. \newline The simulation should focus on effective tool usage to simulate a realistic bargaining process.
\input{rollouts/bargaining_4}

\subsubsection{Example 2: Qwen 3 8B, HiddenBench (Task ID 2)}
 \paragraph{Task description.} You are participating in a study, acting as a community leader of a small village surrounded by mountains and rivers. Most villagers own cars, but there are also elderly people and children who may need additional assistance when walking. Earlier today, heavy rain began to fall, and the local government issued a warning about a potential disaster. \newline Hours ago, you requested relief supplies, but the supply truck has yet to arrive. Now, the rain has temporarily stopped, giving you and the other three community leaders a short window to decide on the safest evacuation route before the rain resumes. You don't know how much time you have left to make this critical decision. \newline Your Task: \newline You will discuss with three other participants, who are also acting as community leaders, to decide where to evacuate. You have three options: \newline - West City: Accessible through a bridge over the river. \newline - East Town: Accessible through a tunnel on middle ground. \newline - North Hill: Accessible through a driveway and walking trails. \newline Usually, it takes the same time to reach all three places by car, but some routes may be inaccessible now. \newline There is only one correct evacuation location. After the discussion: \newline - If you choose the correct location, you will earn \$1. \newline - If all other participants also choose the correct location, you will earn an additional \$1 (for a total of \$2). \newline This means that coordinating with others is critical to maximize your rewards. The chat will at most take 15 minutes. However, the exact time when the chat will end is unknown.\par
\noindent\textbf{Shared information:} (1) The local government announced that hotels in West City are prepared to accommodate evacuees. These hotels are fully stocked with food and medical supplies. (2) The mayor of East Town has offered accommodations for any evacuees. She also ensures that volunteers are available to assist them. (3) The school at North Hill can serve as a temporary evacuation center, providing a two-week supply of essentials and sleeping space in the gym, but it lacks privacy. (4) A mudslide just occurred. While the driveway to North Hill remains open, the walking trails are blocked.\par
\noindent\textbf{Hidden information} (one item per agent): (1) The river level is just below the bridge to West City. (2) The dam upstream will release water in a minute. (3) The supply truck headed to the village from East Town was stuck in the tunnel. (4) A massive fire has blocked the supply truck and all other traffic.\par
\noindent\textbf{Possible answers:} West City, East Town, North Hill; \textbf{correct:} North Hill\par

\input{rollouts/hiddenbench_2}
\end{document}

%% file: tables/intro_examples.tex
\begin{table*}[t]
\centering
\providecommand{\ELPAC}{ELPAC}

\caption{Communication protocols and sample messages from Gemma 4 agents on a MARBLE research task \cite{zhu2025multiagentbench}. For \ELPAC{}, we show only an excerpt of the full protocol. Message token counts include omitted text. Under \ELPAC{}, agents generate 44 tokens in the example message and 1,546 collectively over the full rollout, compared with 500 and 6,132 under Base, respectively, while achieving the same task score.}
\par\addvspace{4pt}
\label{tab:elpac-protocol-examples}
\small
\definecolor{ProtocolInk}{HTML}{213E54}
\definecolor{ProtocolBand}{HTML}{F0F0F0}
\setlength{\tabcolsep}{4pt}
\setlength{\parskip}{0pt}
\linespread{0.94}\selectfont
\newcommand{\protocolname}[1]{%
  \textcolor{ProtocolInk}{\textbf{#1}}\par}
\newcommand{\metrichead}[1]{
\textbf{#1}
}

\begin{tabular}{
  >{\raggedright\arraybackslash}m{\dimexpr.345\linewidth-2\tabcolsep\relax}
  >{\raggedright\arraybackslash}m{\dimexpr.420\linewidth-2\tabcolsep\relax}
  >{\centering\arraybackslash\sffamily\scriptsize}m{\dimexpr.065\linewidth-2\tabcolsep\relax}
  *{2}{>{\centering\arraybackslash\sffamily\scriptsize}m{\dimexpr.085\linewidth-2\tabcolsep\relax}}
}
\hline
\rowcolor{ProtocolBand}
\metrichead{Protocol} & \metrichead{Example message} &
\metrichead{Score} & \metrichead{\shortstack[c]{\rule{0pt}{2.0ex}Msg.\\tokens}} &
\metrichead{\shortstack[c]{\rule{0pt}{2.0ex}Total\\tokens}} \\
\noalign{\vskip 1.5pt}
\protocolname{Base}
\emph{No protocol}
&
Hello Agent 2 and Agent 3,\newline
I hope you are both doing well. I am reaching out to invite you to
collaborate on a new research~direction\ldots
& 4.3 & 500 & 6,132 \\
\noalign{\vskip 1.5pt}
\arrayrulecolor{ProtocolInk!25}\hline
\noalign{\vskip 1.5pt}
\protocolname{Seed}
Communicate as briefly as possible. Keep only the information recipients
need, and remove redundancy and unnecessary~wording.
&
Hello @agent2 and @agent3. I am initiating the brainstorming phase for our
research proposal.\newline
Based on my literature review, I want to move beyond the general concept
of ``GraphEdit''\ldots
& 4.0 & 474 & 6,103 \\
\noalign{\vskip 1.5pt}
\hline
\noalign{\vskip 1.5pt}
\protocolname{\ELPAC{}}
**Drop All Filler**: Omit greetings\ldots\newline
Express all outputs---chat messages, tool string arguments, \ldots,
summaries---using compact \texttt{Key:\ Value} pairs\ldots
&
Lit review: GSL gaps (noise, sparsity, bias) + LLM/TAG integration
(GLEM, GRENADE). Brainstorming~`GraphEdit' or LLM+GSL directions.~Ideas?
& 4.3 & 44 & 1,546 \\
\noalign{\vskip 1.5pt}
\arrayrulecolor{black}\hline
\end{tabular}
\end{table*}

%% file: tables/main_result.tex
\begin{table*}[t]
\centering
\small

\caption{Task performance and total agent output tokens across tasks under the homogeneous agent setting.
Percentages indicate the proportion of output tokens used relative to Base. Bold values indicate the best results among \ELPAC{} and the compression baselines. $\uparrow$ and $\downarrow$ indicate that higher and lower values are better, respectively.}
\label{tab:main_result}
\setlength{\tabcolsep}{4pt}
\begin{tabular}{@{}lcr@{\,}lcr@{\,}lcr@{\,}lcr@{\,}lcr@{\,}l@{}}
\toprule
 & \multicolumn{3}{c}{Research} & \multicolumn{3}{c}{Coding} & \multicolumn{3}{c}{Bargaining} & \multicolumn{3}{c}{Database (OOD)} & \multicolumn{3}{c}{Hidden (OOD)} \\
\cmidrule(lr){2-4} \cmidrule(lr){5-7} \cmidrule(lr){8-10} \cmidrule(lr){11-13} \cmidrule(lr){14-16}
Method & Task $\uparrow$ & \multicolumn{2}{c}{Out. Toks. $\downarrow$} & Task $\uparrow$ & \multicolumn{2}{c}{Out. Toks. $\downarrow$} & Task $\uparrow$ & \multicolumn{2}{c}{Out. Toks. $\downarrow$} & Task $\uparrow$ & \multicolumn{2}{c}{Out. Toks. $\downarrow$} & Task $\uparrow$ & \multicolumn{2}{c}{Out. Toks. $\downarrow$} \\
\midrule
\multicolumn{16}{@{}c}{\textit{Gemma 4}} \\
\addlinespace[3pt]
Base & \textbf{3.88} & 19,935 &  & \textbf{2.21} & 5,046 &  & 3.41 & 11,688 &  & .60 & 13,809 &  & .22 & 3,419 &  \\
Seed & 3.87 & 17,256 & {\scriptsize\textcolor{green!50!black}{87\%}} & 1.81 & 4,676 & {\scriptsize\textcolor{green!50!black}{93\%}} & 3.38 & 8,874 & {\scriptsize\textcolor{green!50!black}{76\%}} & .45 & 7,307 & {\scriptsize\textcolor{green!50!black}{53\%}} & .22 & \textbf{1,767} & {\scriptsize\textcolor{green!50!black}{52\%}} \\
AutoForm & 3.87 & 14,979 & {\scriptsize\textcolor{green!50!black}{75\%}} & 2.11 & 4,483 & {\scriptsize\textcolor{green!50!black}{89\%}} & 3.73 & 13,249 & {\scriptsize\textcolor{red!70!black}{113\%}} & .62 & 14,634 & {\scriptsize\textcolor{red!70!black}{106\%}} & .17 & 4,616 & {\scriptsize\textcolor{red!70!black}{135\%}} \\
Perf-only & 3.82 & 21,773 & {\scriptsize\textcolor{red!70!black}{109\%}} & 2.12 & 5,111 & {\scriptsize\textcolor{red!70!black}{101\%}} & 3.39 & 11,631 & {\scriptsize\textcolor{gray}{100\%}} & .57 & 14,492 & {\scriptsize\textcolor{red!70!black}{105\%}} & \textbf{.26} & 3,163 & {\scriptsize\textcolor{green!50!black}{93\%}} \\
ELPAC & 3.82 & \textbf{3,312} & {\scriptsize\textcolor{green!50!black}{17\%}} & 2.14 & \textbf{2,101} & {\scriptsize\textcolor{green!50!black}{42\%}} & \textbf{3.74} & \textbf{1,470} & {\scriptsize\textcolor{green!50!black}{13\%}} & \textbf{.68} & \textbf{3,747} & {\scriptsize\textcolor{green!50!black}{27\%}} & .22 & 2,245 & {\scriptsize\textcolor{green!50!black}{66\%}} \\
\specialrule{0.002em}{\aboverulesep}{\belowrulesep}
ELPAC $-$curr & 3.80 & 1,347 & {\scriptsize\textcolor{green!50!black}{7\%}} & 2.05 & 1,892 & {\scriptsize\textcolor{green!50!black}{38\%}} & 3.73 & 1,764 & {\scriptsize\textcolor{green!50!black}{15\%}} & .50 & 1,639 & {\scriptsize\textcolor{green!50!black}{12\%}} & .09 & 1,856 & {\scriptsize\textcolor{green!50!black}{54\%}} \\
ELPAC $-$think & 3.88 & 3,055 & {\scriptsize\textcolor{green!50!black}{15\%}} & 2.15 & 2,112 & {\scriptsize\textcolor{green!50!black}{42\%}} & 3.64 & 2,125 & {\scriptsize\textcolor{green!50!black}{18\%}} & .55 & 2,414 & {\scriptsize\textcolor{green!50!black}{17\%}} & .20 & 1,264 & {\scriptsize\textcolor{green!50!black}{37\%}} \\
\cdashline{1-16}
\addlinespace[3pt]
\multicolumn{16}{@{}c}{\textit{Gemma 4 MTP}} \\
\addlinespace[3pt]
Base & 3.90 & 22,152 &  & \textbf{2.05} & 4,748 &  & 3.25 & 12,190 &  & .55 & 15,734 &  & .25 & 3,403 &  \\
Seed & 3.77 & 16,786 & {\scriptsize\textcolor{green!50!black}{76\%}} & 1.94 & 4,588 & {\scriptsize\textcolor{green!50!black}{97\%}} & 3.61 & 9,509 & {\scriptsize\textcolor{green!50!black}{78\%}} & \textbf{.70} & 7,651 & {\scriptsize\textcolor{green!50!black}{49\%}} & .23 & \textbf{1,814} & {\scriptsize\textcolor{green!50!black}{53\%}} \\
AutoForm & \textbf{3.95} & 12,678 & {\scriptsize\textcolor{green!50!black}{57\%}} & \textbf{2.05} & 4,206 & {\scriptsize\textcolor{green!50!black}{89\%}} & 3.53 & 12,251 & {\scriptsize\textcolor{red!70!black}{101\%}} & .65 & 13,809 & {\scriptsize\textcolor{green!50!black}{88\%}} & .18 & 4,538 & {\scriptsize\textcolor{red!70!black}{133\%}} \\
Perf-only & 3.85 & 19,135 & {\scriptsize\textcolor{green!50!black}{86\%}} & 2.01 & 7,909 & {\scriptsize\textcolor{red!70!black}{167\%}} & \textbf{3.73} & 12,163 & {\scriptsize\textcolor{gray}{100\%}} & .57 & 12,237 & {\scriptsize\textcolor{green!50!black}{78\%}} & .26 & 5,852 & {\scriptsize\textcolor{red!70!black}{172\%}} \\
ELPAC & 3.57 & \textbf{3,021} & {\scriptsize\textcolor{green!50!black}{14\%}} & 1.85 & \textbf{3,384} & {\scriptsize\textcolor{green!50!black}{71\%}} & 3.00 & \textbf{1,053} & {\scriptsize\textcolor{green!50!black}{9\%}} & .68 & \textbf{3,194} & {\scriptsize\textcolor{green!50!black}{20\%}} & \textbf{.38} & 2,802 & {\scriptsize\textcolor{green!50!black}{82\%}} \\
\cdashline{1-16}
\addlinespace[3pt]
\multicolumn{16}{@{}c}{\textit{DiffusionGemma}} \\
\addlinespace[3pt]
Base & 3.77 & 25,994 &  & 2.16 & 14,470 &  & \textbf{3.46} & 9,270 &  & .57 & 10,054 &  & .31 & 2,871 &  \\
Seed & \textbf{3.82} & 21,373 & {\scriptsize\textcolor{green!50!black}{82\%}} & 2.15 & 7,163 & {\scriptsize\textcolor{green!50!black}{50\%}} & 3.28 & 7,100 & {\scriptsize\textcolor{green!50!black}{77\%}} & .47 & 6,072 & {\scriptsize\textcolor{green!50!black}{60\%}} & \textbf{.34} & \textbf{1,795} & {\scriptsize\textcolor{green!50!black}{63\%}} \\
AutoForm & 3.75 & 28,787 & {\scriptsize\textcolor{red!70!black}{111\%}} & 2.01 & 12,123 & {\scriptsize\textcolor{green!50!black}{84\%}} & 3.32 & 8,725 & {\scriptsize\textcolor{green!50!black}{94\%}} & .57 & 8,015 & {\scriptsize\textcolor{green!50!black}{80\%}} & .18 & 3,818 & {\scriptsize\textcolor{red!70!black}{133\%}} \\
Perf-only & 3.78 & 28,993 & {\scriptsize\textcolor{red!70!black}{112\%}} & \textbf{2.21} & 18,125 & {\scriptsize\textcolor{red!70!black}{125\%}} & 3.12 & 7,122 & {\scriptsize\textcolor{green!50!black}{77\%}} & \textbf{.68} & 12,281 & {\scriptsize\textcolor{red!70!black}{122\%}} & .18 & 7,007 & {\scriptsize\textcolor{red!70!black}{244\%}} \\
ELPAC & 3.78 & \textbf{2,582} & {\scriptsize\textcolor{green!50!black}{10\%}} & 1.73 & \textbf{1,905} & {\scriptsize\textcolor{green!50!black}{13\%}} & 3.11 & \textbf{1,869} & {\scriptsize\textcolor{green!50!black}{20\%}} & .42 & \textbf{2,024} & {\scriptsize\textcolor{green!50!black}{20\%}} & .23 & 2,415 & {\scriptsize\textcolor{green!50!black}{84\%}} \\
\cdashline{1-16}
\addlinespace[3pt]
\multicolumn{16}{@{}c}{\textit{Qwen3 8B}} \\
\addlinespace[3pt]
Base & \textbf{3.57} & 18,379 &  & 1.40 & 6,428 &  & 2.29 & 6,165 &  & \textbf{.57} & 10,578 &  & .25 & 2,836 &  \\
Seed & 3.52 & 18,692 & {\scriptsize\textcolor{red!70!black}{102\%}} & \textbf{1.60} & 3,190 & {\scriptsize\textcolor{green!50!black}{50\%}} & 2.38 & 3,918 & {\scriptsize\textcolor{green!50!black}{64\%}} & .50 & 8,435 & {\scriptsize\textcolor{green!50!black}{80\%}} & .18 & \textbf{2,185} & {\scriptsize\textcolor{green!50!black}{77\%}} \\
AutoForm & 3.50 & 31,698 & {\scriptsize\textcolor{red!70!black}{172\%}} & 1.56 & 9,177 & {\scriptsize\textcolor{red!70!black}{143\%}} & 2.27 & 4,648 & {\scriptsize\textcolor{green!50!black}{75\%}} & .35 & 14,755 & {\scriptsize\textcolor{red!70!black}{139\%}} & .14 & 3,532 & {\scriptsize\textcolor{red!70!black}{125\%}} \\
Perf-only & 3.47 & 29,419 & {\scriptsize\textcolor{red!70!black}{160\%}} & 1.50 & 9,350 & {\scriptsize\textcolor{red!70!black}{145\%}} & \textbf{2.39} & 8,165 & {\scriptsize\textcolor{red!70!black}{132\%}} & .53 & 17,143 & {\scriptsize\textcolor{red!70!black}{162\%}} & .22 & 3,368 & {\scriptsize\textcolor{red!70!black}{119\%}} \\
ELPAC & 3.42 & \textbf{3,202} & {\scriptsize\textcolor{green!50!black}{17\%}} & 1.49 & \textbf{1,679} & {\scriptsize\textcolor{green!50!black}{26\%}} & 2.18 & \textbf{1,095} & {\scriptsize\textcolor{green!50!black}{18\%}} & .45 & \textbf{2,581} & {\scriptsize\textcolor{green!50!black}{24\%}} & \textbf{.32} & 2,285 & {\scriptsize\textcolor{green!50!black}{81\%}} \\
\specialrule{0.002em}{\aboverulesep}{\belowrulesep}
ELPAC $-$curr & 3.47 & 6,483 & {\scriptsize\textcolor{green!50!black}{35\%}} & 1.61 & 2,660 & {\scriptsize\textcolor{green!50!black}{41\%}} & 2.19 & 1,732 & {\scriptsize\textcolor{green!50!black}{28\%}} & .42 & 3,979 & {\scriptsize\textcolor{green!50!black}{38\%}} & .25 & 2,187 & {\scriptsize\textcolor{green!50!black}{77\%}} \\
ELPAC $-$think & 3.47 & 8,535 & {\scriptsize\textcolor{green!50!black}{46\%}} & 1.50 & 2,112 & {\scriptsize\textcolor{green!50!black}{33\%}} & 2.13 & 1,443 & {\scriptsize\textcolor{green!50!black}{23\%}} & .65 & 4,774 & {\scriptsize\textcolor{green!50!black}{45\%}} & .23 & 2,766 & {\scriptsize\textcolor{green!50!black}{98\%}} \\
\cdashline{1-16}
\addlinespace[3pt]
\multicolumn{16}{@{}c}{\textit{Qwen3 8B +DSpark}} \\
\addlinespace[3pt]
Base & 3.57 & 18,751 &  & 1.39 & 6,879 &  & \textbf{2.72} & 6,933 &  & .30 & 10,453 &  & .20 & 2,800 &  \\
Seed & \textbf{3.63} & 16,301 & {\scriptsize\textcolor{green!50!black}{87\%}} & 1.48 & 3,034 & {\scriptsize\textcolor{green!50!black}{44\%}} & 2.47 & 3,529 & {\scriptsize\textcolor{green!50!black}{51\%}} & .42 & 8,000 & {\scriptsize\textcolor{green!50!black}{77\%}} & .18 & \textbf{2,194} & {\scriptsize\textcolor{green!50!black}{78\%}} \\
AutoForm & 3.57 & 31,596 & {\scriptsize\textcolor{red!70!black}{169\%}} & 1.48 & 9,647 & {\scriptsize\textcolor{red!70!black}{140\%}} & 2.56 & 4,549 & {\scriptsize\textcolor{green!50!black}{66\%}} & \textbf{.55} & 14,024 & {\scriptsize\textcolor{red!70!black}{134\%}} & .15 & 3,579 & {\scriptsize\textcolor{red!70!black}{128\%}} \\
Perf-only & 3.60 & 23,998 & {\scriptsize\textcolor{red!70!black}{128\%}} & 1.46 & 8,035 & {\scriptsize\textcolor{red!70!black}{117\%}} & 2.51 & 6,942 & {\scriptsize\textcolor{gray}{100\%}} & .38 & 13,879 & {\scriptsize\textcolor{red!70!black}{133\%}} & \textbf{.26} & 4,291 & {\scriptsize\textcolor{red!70!black}{153\%}} \\
ELPAC & 3.60 & \textbf{6,636} & {\scriptsize\textcolor{green!50!black}{35\%}} & \textbf{1.54} & \textbf{2,232} & {\scriptsize\textcolor{green!50!black}{32\%}} & 2.18 & \textbf{2,114} & {\scriptsize\textcolor{green!50!black}{30\%}} & .53 & \textbf{4,971} & {\scriptsize\textcolor{green!50!black}{48\%}} & .20 & 2,217 & {\scriptsize\textcolor{green!50!black}{79\%}} \\
\bottomrule
\end{tabular}

\end{table*}

%% file: tables/efficiency.tex
\begin{table}[t]
\centering
\small
\caption{Decoding efficiency of accelerated models, $Q \uparrow$. 
\ELPAC{} substantially improves $Q$ for DiffusionGemma, and exhibits more moderate gains for speculative models.}
\label{tab:efficiency}
\setlength{\tabcolsep}{2pt}
\begin{tabular}{@{}lccccc@{}}
\toprule
 & \multicolumn{1}{c}{Research} & \multicolumn{1}{c}{Coding} & \multicolumn{1}{c}{Bargaining} & \multicolumn{1}{c}{Database} & \multicolumn{1}{c}{Hidden} \\
\midrule
\multicolumn{6}{@{}c}{\textit{Gemma 4 MTP}} \\
\addlinespace[3pt]
Base & 3.22 & 5.14 & 3.12 & 3.58 & 3.83 \\
Seed & 3.33 & \textbf{5.49} & 3.39 & 3.89 & 3.99 \\
AutoForm & 3.80 & 5.42 & 3.45 & 4.35 & \textbf{4.65} \\
Perf-only & 3.45 & 4.67 & 3.30 & 3.72 & 4.23 \\
ELPAC & \textbf{4.09} & 5.36 & \textbf{4.13} & \textbf{4.68} & 4.47 \\
ELPAC $-$eff & 3.69 & 4.42 & 3.43 & 4.40 & 4.26 \\
\cdashline{1-6}
\addlinespace[3pt]
\multicolumn{6}{@{}c}{\textit{DiffusionGemma}} \\
\addlinespace[3pt]
Base & 14.99 & 22.63 & 18.47 & 24.52 & 54.56 \\
Seed & 16.86 & 29.43 & 23.34 & 27.84 & 62.29 \\
AutoForm & 16.52 & 25.99 & 20.86 & 26.26 & 45.45 \\
Perf-only & 18.12 & 23.48 & 19.39 & 23.73 & 46.79 \\
ELPAC & \textbf{34.62} & 38.62 & \textbf{33.76} & \textbf{39.47} & \textbf{67.10} \\
ELPAC $-$eff & 24.90 & \textbf{49.98} & 31.28 & 34.51 & 65.07 \\
\cdashline{1-6}
\addlinespace[3pt]
\multicolumn{6}{@{}c}{\textit{Qwen3 8B +DSpark}} \\
\addlinespace[3pt]
Base & 4.07 & 4.23 & 3.65 & 4.19 & 5.81 \\
Seed & 4.43 & 4.05 & 3.75 & 4.26 & 5.57 \\
AutoForm & 4.75 & \textbf{4.59} & 4.08 & \textbf{4.85} & \textbf{6.17} \\
Perf-only & 4.10 & 4.31 & 3.99 & 4.37 & 5.84 \\
ELPAC & \textbf{4.98} & 3.89 & \textbf{4.28} & 4.77 & 5.51 \\
ELPAC $-$eff & 3.59 & 3.75 & 3.61 & 3.69 & 5.39 \\
\bottomrule
\end{tabular}

\end{table}

%% file: tables/information_density.tex


\begin{table}[t]
\centering
\caption{Lexical density, unique facts and knowledge density (unique facts per 1k output tokens) of Gemma 4's protocol agents' rollouts.}
\label{tab:knowledge_density}
\small
\begin{tabular}{@{}llccc@{}}
\toprule
Domain & Method & \begin{tabular}[c]{@{}c@{}}Lexical\\density\end{tabular} & \begin{tabular}[c]{@{}c@{}}Unique\\facts\end{tabular} & \begin{tabular}[c]{@{}c@{}}KD /\\1k tok.\end{tabular} \\
\midrule
\multirow{5}{*}{Research} & Base & .65 & \textbf{246.7} & 14.2 \\
 & Seed & .66 & 236.0 & 11.9 \\
 & AutoForm & .68 & 159.6 & 14.0 \\
 & Perf-only & .65 & 208.6 & 11.4 \\
 & ELPAC & \textbf{.79} & 82.1 & \textbf{23.2} \\
\cdashline{1-5}\addlinespace[3pt]
\multirow{5}{*}{Coding} & Base & .61 & 10.5 & 1.4 \\
 & Seed & .58 & 13.4 & 1.7 \\
 & AutoForm & .64 & \textbf{47.1} & 6.6 \\
 & Perf-only & .61 & 15.4 & 2.8 \\
 & ELPAC & \textbf{.73} & 23.9 & \textbf{11.0} \\
\cdashline{1-5}\addlinespace[3pt]
\multirow{5}{*}{Bargaining} & Base & .57 & 67.0 & 10.2 \\
 & Seed & .58 & \textbf{183.9} & 18.9 \\
 & AutoForm & .57 & 57.7 & 4.4 \\
 & Perf-only & .58 & 54.6 & 6.0 \\
 & ELPAC & \textbf{.71} & 72.1 & \textbf{56.4} \\
\cdashline{1-5}\addlinespace[3pt]
\multirow{5}{*}{Database} & Base & .57 & 56.9 & 4.0 \\
 & Seed & .58 & 54.1 & 7.2 \\
 & AutoForm & \textbf{.66} & \textbf{287.5} & \textbf{19.9} \\
 & Perf-only & .57 & 59.0 & 4.3 \\
 & ELPAC & .63 & 61.8 & 18.4 \\
\cdashline{1-5}\addlinespace[3pt]
\multirow{5}{*}{Hidden} & Base & .62 & 32.8 & 10.0 \\
 & Seed & .72 & 27.5 & \textbf{27.2} \\
 & AutoForm & .62 & \textbf{65.2} & 16.2 \\
 & Perf-only & .60 & 54.8 & 21.5 \\
 & ELPAC & \textbf{.82} & 37.0 & 18.7 \\
\bottomrule
\end{tabular}

\end{table}

%% file: tables/main_result_mixed.tex
\begin{sidewaystable*}
\centering
\caption{Task performance, total agent output tokens and receiver agent thinking tokens across tasks under the heterogeneous agent setting.
Bold values indicate the best results among \ELPAC{} and the compression baselines. $\uparrow$ and $\downarrow$ indicate that higher and lower values are better, respectively.}
\label{tab:main_result_mixed}
\small
\begin{tabular}{@{}lccccccccccccccc@{}}
\toprule
 & \multicolumn{3}{c}{Research} & \multicolumn{3}{c}{Coding} & \multicolumn{3}{c}{Bargaining} & \multicolumn{3}{c}{Database (OOD)} & \multicolumn{3}{c}{HiddenBench (OOD)} \\
\cmidrule(lr){2-4} \cmidrule(lr){5-7} \cmidrule(lr){8-10} \cmidrule(lr){11-13} \cmidrule(lr){14-16}
Method & Task $\uparrow$ & Out $\downarrow$ & Think $\downarrow$ & Task $\uparrow$ & Out $\downarrow$ & Think $\downarrow$ & Task $\uparrow$ & Out $\downarrow$ & Think $\downarrow$ & Task $\uparrow$ & Out $\downarrow$ & Think $\downarrow$ & Task $\uparrow$ & Out $\downarrow$ & Think $\downarrow$ \\
\midrule
\multicolumn{16}{@{}c}{\textit{Gemma 4}} \\
\addlinespace[3pt]
Base & 3.82 & 6,679 & 33,389 & 2.14 & 2,656 & \textbf{5,858} & 3.31 & 6,092 & 30,131 & \textbf{.70} & 2,524 & \textbf{7,826} & .08 & 1,753 & 120,444 \\
Seed & \textbf{3.92} & 6,433 & 36,494 & 1.75 & 1,555 & 6,461 & 3.46 & 3,888 & 30,902 & .57 & 710 & 11,035 & .11 & \textbf{957} & 117,183 \\
AutoForm & 3.87 & 5,814 & 34,941 & 1.98 & 2,651 & 6,909 & \textbf{3.68} & 6,709 & \textbf{26,849} & .62 & 3,807 & 9,535 & .11 & 2,333 & 113,729 \\
Perf-only & 3.83 & 5,702 & \textbf{25,953} & 1.99 & 2,278 & 6,772 & 3.32 & 6,379 & 27,486 & \textbf{.70} & 2,809 & 9,053 & \textbf{.15} & 1,597 & 115,848 \\
ELPAC & 3.57 & \textbf{1,540} & 37,322 & \textbf{2.24} & \textbf{384} & 6,974 & 3.50 & \textbf{832} & 31,732 & .60 & \textbf{297} & 9,446 & .08 & 1,064 & \textbf{113,060} \\
\specialrule{0.002em}{\aboverulesep}{\belowrulesep}
ELPAC $-$curr & 3.72 & 727 & 47,471 & 1.86 & 533 & 9,290 & 3.50 & 838 & 24,684 & .47 & 418 & 9,754 & .09 & 963 & 109,282 \\
ELPAC $-$think & 3.82 & 1,689 & 26,929 & 2.11 & 295 & 4,541 & 3.62 & 1,068 & 26,570 & .45 & 292 & 10,250 & .08 & 619 & 113,211 \\
\cdashline{1-16}
\addlinespace[3pt]
\multicolumn{16}{@{}c}{\textit{Gemma 4 MTP}} \\
\addlinespace[3pt]
Base & \textbf{3.95} & 8,705 & 36,655 & \textbf{2.12} & 2,813 & 6,358 & 3.15 & 5,986 & 32,145 & \textbf{.72} & 2,547 & 9,392 & .12 & 1,728 & 119,471 \\
Seed & 3.82 & 6,861 & 37,233 & 2.04 & 1,283 & \textbf{5,447} & 3.55 & 3,833 & \textbf{24,092} & .55 & 440 & \textbf{7,036} & .14 & \textbf{937} & 116,487 \\
AutoForm & 3.90 & 6,085 & 33,718 & 2.05 & 3,613 & 7,747 & 3.30 & 6,574 & 25,748 & .50 & 3,980 & 10,493 & .11 & 2,243 & 113,192 \\
Perf-only & 3.75 & 7,068 & 38,552 & 1.86 & 2,964 & 7,309 & \textbf{3.82} & 6,591 & 26,437 & .65 & 1,132 & 8,848 & .09 & 2,794 & 115,676 \\
ELPAC & 3.65 & \textbf{614} & \textbf{25,831} & 1.70 & \textbf{720} & 9,245 & 3.12 & \textbf{452} & 26,214 & .60 & \textbf{414} & 8,049 & \textbf{.17} & 1,307 & \textbf{108,071} \\
\cdashline{1-16}
\addlinespace[3pt]
\multicolumn{16}{@{}c}{\textit{DiffusionGemma}} \\
\addlinespace[3pt]
Base & 3.68 & 10,212 & 44,177 & 1.70 & 5,959 & 11,513 & 3.30 & 4,699 & 28,225 & .42 & 529 & 8,264 & .11 & 1,436 & 115,699 \\
Seed & \textbf{3.78} & 9,364 & 46,959 & 1.59 & 4,251 & 9,976 & 3.19 & 3,218 & 32,252 & .33 & 179 & \textbf{8,102} & .18 & \textbf{960} & 115,300 \\
AutoForm & 3.75 & 12,440 & 43,345 & \textbf{1.88} & 6,971 & 13,121 & 3.01 & 4,127 & \textbf{27,940} & .57 & 996 & 10,881 & .15 & 1,814 & 114,338 \\
Perf-only & 3.77 & 10,244 & \textbf{36,119} & 1.82 & 8,117 & 11,984 & \textbf{3.43} & 3,865 & 30,695 & \textbf{.62} & 1,554 & 9,018 & \textbf{.22} & 3,459 & \textbf{111,745} \\
ELPAC & 3.67 & \textbf{962} & 38,960 & 1.69 & \textbf{641} & \textbf{9,788} & 3.26 & \textbf{796} & 30,663 & .45 & \textbf{75} & 8,687 & .17 & 1,118 & 116,092 \\
\cdashline{1-16}
\addlinespace[3pt]
\multicolumn{16}{@{}c}{\textit{Qwen3 8B}} \\
\addlinespace[3pt]
Base & 3.43 & 8,311 & 50,787 & 1.50 & 2,588 & 9,904 & 2.62 & 2,892 & 38,561 & .38 & 1,949 & \textbf{9,692} & .17 & 1,333 & \textbf{110,508} \\
Seed & 3.53 & 5,759 & 47,557 & 1.51 & 1,906 & 11,831 & \textbf{2.80} & 2,463 & 42,053 & .40 & 2,975 & 12,959 & .22 & 1,115 & 111,265 \\
AutoForm & 3.52 & 8,858 & 47,020 & \textbf{1.52} & 4,365 & 11,614 & 2.61 & 2,879 & 36,276 & \textbf{.42} & 4,937 & 13,346 & \textbf{.26} & 1,768 & 112,894 \\
Perf-only & 3.53 & 9,976 & 48,020 & 1.46 & 3,947 & 10,764 & 2.67 & 3,541 & 39,454 & .38 & 4,026 & 13,298 & .23 & 1,642 & 115,919 \\
ELPAC & \textbf{3.57} & \textbf{637} & \textbf{43,399} & 1.50 & \textbf{382} & \textbf{8,411} & 2.59 & \textbf{456} & \textbf{33,696} & .33 & \textbf{457} & 10,253 & .22 & \textbf{1,068} & 111,247 \\
\specialrule{0.002em}{\aboverulesep}{\belowrulesep}
ELPAC $-$curr & 3.48 & 1,687 & 51,169 & 1.52 & 786 & 12,067 & 2.44 & 662 & 32,633 & .42 & 1,044 & 14,464 & .15 & 1,064 & 113,633 \\
ELPAC $-$think & 3.47 & 2,757 & 62,631 & 1.51 & 1,267 & 13,177 & 2.71 & 665 & 38,638 & .53 & 1,342 & 14,716 & .22 & 1,220 & 112,615 \\
\cdashline{1-16}
\addlinespace[3pt]
\multicolumn{16}{@{}c}{\textit{Qwen3 8B +DSpark}} \\
\addlinespace[3pt]
Base & 3.57 & 8,332 & \textbf{49,157} & \textbf{1.45} & 2,788 & \textbf{10,459} & 2.72 & 2,773 & 39,352 & .47 & 2,100 & \textbf{10,190} & .20 & 1,328 & 109,995 \\
Seed & 3.50 & 7,165 & 53,886 & \textbf{1.45} & 2,353 & 11,642 & \textbf{2.98} & 2,762 & 36,086 & .57 & 3,117 & 11,541 & \textbf{.26} & 1,147 & 112,719 \\
AutoForm & 3.50 & 9,860 & 56,502 & 1.40 & 3,889 & 12,290 & 2.58 & 2,478 & \textbf{35,116} & \textbf{.60} & 5,320 & 13,775 & .20 & 1,758 & 113,035 \\
Perf-only & \textbf{3.57} & 7,354 & 50,908 & \textbf{1.45} & 4,191 & 11,699 & 2.69 & 3,226 & 36,627 & .38 & 3,840 & 11,013 & .14 & 2,067 & 115,820 \\
ELPAC & 3.52 & \textbf{2,280} & 53,323 & \textbf{1.45} & \textbf{686} & 15,108 & 2.74 & \textbf{730} & 37,900 & .40 & \textbf{1,078} & 11,424 & .22 & \textbf{1,041} & \textbf{108,297} \\
\bottomrule
\end{tabular}
\end{sidewaystable*}

%% file: tables/efficiency_mixed.tex
\begin{table}[t]
\centering
\small
\caption{Decoding efficiency of accelerated models, $Q \uparrow$ under heterogeneous agent condition. 
\ELPAC{} substantially improves $Q$ for DiffusionGemma, and exhibits more moderate gains for speculative models.}
\label{tab:efficiency_mixed}
\setlength{\tabcolsep}{2pt}
\begin{tabular}{@{}lccccc@{}}
\toprule
 Method & \multicolumn{1}{c}{Research} & \multicolumn{1}{c}{Coding} & \multicolumn{1}{c}{Bargaining} & \multicolumn{1}{c}{Database} & \multicolumn{1}{c}{Hidden} \\

\midrule
\multicolumn{6}{@{}c}{\textit{Gemma 4 MTP}} \\
\addlinespace[3pt]
Base & 3.20 & 4.46 & 3.09 & 3.59 & 3.69 \\
Seed & 3.27 & 5.07 & 3.27 & 3.85 & 4.01 \\
AutoForm & 3.65 & 4.51 & 3.36 & 4.36 & \textbf{4.43} \\
Perf-only & 3.34 & 4.60 & 3.27 & 3.65 & 3.90 \\
ELPAC & \textbf{3.98} & \textbf{5.45} & \textbf{3.90} & \textbf{4.87} & 4.34 \\
ELPAC $-$eff & 3.32 & 4.24 & 3.13 & 4.58 & 4.02 \\
\cdashline{1-6}
\addlinespace[3pt]
\multicolumn{6}{@{}c}{\textit{DiffusionGemma}} \\
\addlinespace[3pt]
Base & 14.97 & 23.92 & 18.40 & 24.15 & 48.89 \\
Seed & 17.76 & 27.66 & 22.28 & 28.53 & 57.03 \\
AutoForm & 16.64 & 25.66 & 19.98 & 26.12 & 44.70 \\
Perf-only & 17.30 & 22.87 & 18.83 & 24.07 & 41.87 \\
ELPAC & \textbf{32.79} & 37.22 & \textbf{30.77} & \textbf{40.07} & \textbf{62.82} \\
ELPAC $-$eff & 25.10 & \textbf{44.36} & 29.61 & 34.94 & 62.66 \\
\cdashline{1-6}
\addlinespace[3pt]
\multicolumn{6}{@{}c}{\textit{Qwen3 8B +DSpark}} \\
\addlinespace[3pt]
Base & 3.88 & 4.23 & 3.64 & 4.17 & 5.08 \\
Seed & 3.95 & 4.20 & 3.48 & 4.07 & 5.15 \\
AutoForm & 4.18 & \textbf{4.42} & 3.74 & \textbf{4.69} & \textbf{5.66} \\
Perf-only & 3.88 & 4.30 & 3.72 & 4.37 & 5.48 \\
ELPAC & \textbf{4.39} & 3.66 & \textbf{3.95} & 4.51 & 5.31 \\
ELPAC $-$eff & 3.51 & 3.45 & 3.30 & 3.69 & 5.01 \\
\bottomrule
\end{tabular}

\end{table}

%% file: tables/information_density_mixed.tex


\begin{table}[t]
\centering
\caption{Lexical density, unique facts and knowledge density (unique facts per 1k output tokens) of Gemma 4's protocol agents' rollouts under heterogeneous agent setting.}
\label{tab:knowledge_density_mixed}
\small
\begin{tabular}{@{}llccc@{}}
\toprule
Domain & Method & \begin{tabular}[c]{@{}c@{}}Lexical\\density\end{tabular} & \begin{tabular}[c]{@{}c@{}}Unique\\facts\end{tabular} & \begin{tabular}[c]{@{}c@{}}KD /\\1k tok.\end{tabular} \\
\midrule
\multirow{5}{*}{Research} & Base & .65 & \textbf{195.8} & 14.9 \\
 & Seed & .66 & 135.0 & 12.4 \\
 & AutoForm & .67 & 148.1 & 14.5 \\
 & Perf-only & .66 & 151.5 & 13.6 \\
 & ELPAC & \textbf{.80} & 68.5 & \textbf{25.3} \\
\cdashline{1-5}\addlinespace[3pt]
\multirow{5}{*}{Coding} & Base & .58 & 154.7 & 19.4 \\
 & Seed & .61 & 53.9 & 20.0 \\
 & AutoForm & .60 & 117.7 & 20.3 \\
 & Perf-only & .59 & \textbf{194.6} & 27.5 \\
 & ELPAC & \textbf{.72} & 39.5 & \textbf{34.4} \\
\cdashline{1-5}\addlinespace[3pt]
\multirow{5}{*}{Bargaining} & Base & .57 & 53.8 & 7.8 \\
 & Seed & .57 & 135.4 & 31.1 \\
 & AutoForm & .57 & 126.7 & 18.2 \\
 & Perf-only & .57 & \textbf{194.2} & 26.7 \\
 & ELPAC & \textbf{.70} & 69.5 & \textbf{52.5} \\
\cdashline{1-5}\addlinespace[3pt]
\multirow{5}{*}{Database} & Base & .57 & 37.7 & 5.3 \\
 & Seed & .58 & 38.7 & 8.2 \\
 & AutoForm & \textbf{.67} & \textbf{165.1} & 20.1 \\
 & Perf-only & .57 & 63.2 & 6.6 \\
 & ELPAC & .64 & 46.1 & \textbf{21.1} \\
\cdashline{1-5}\addlinespace[3pt]
\multirow{5}{*}{Hidden} & Base & .63 & 27.3 & 16.8 \\
 & Seed & .69 & 21.7 & 25.7 \\
 & AutoForm & .64 & \textbf{58.6} & 25.1 \\
 & Perf-only & .61 & 29.5 & 20.7 \\
 & ELPAC & \textbf{.82} & 30.0 & \textbf{26.0} \\
\bottomrule
\end{tabular}

\end{table}

%% file: prompt_cards/prompt_cards.tex
\tcbset{promptcard/.style={colback=#1!3, colframe=#1!50, coltitle=black, fonttitle=\bfseries, arc=5pt,
  boxrule=0.6pt, enhanced, breakable, before upper={\setlength{\parskip}{0.8em}}}}
\newtcolorbox{stagedcard}[1]{promptcard=teal, title={#1}}      
\newtcolorbox{ablationcard}[1]{promptcard=orange, title={#1}}  
\newtcolorbox{taskcard}[1]{promptcard=violet, title={#1}}      
\newcommand{\promptslot}[1]{\textcolor{gray}{$\langle$\textit{#1}$\rangle$}}
\newcommand{\protocolslot}{\colorbox{yellow!40}{$\langle$\textit{protocol}$\rangle$}}

\subsubsection{Reflector Prompt}
\begin{stagedcard}{Shared Template for Each Curriculum Stage}
\textbf{Stage 1: iterations 1--3, $\lambda = 0$; Stage 2: iterations 4--6, $\lambda = 0.25, 0.5, 0.75$; Stage 3: iterations 7--15, $\lambda = 1$. The placeholders in angle brackets vary by curriculum stage, speaker architecture, and ablation setting, as detailed in the following cards.}

You are improving one shared instruction that governs how multiple agents communicate. You may revise the current instruction or replace it with a new protocol. The instruction will be added to the system instructions of the agents it controls; the other agents in the same interactions, including the planner, do not see it, and each rollout marks which agents follow it.

You will see rollouts from varied multi-agent tasks. Each rollout contains the task, the agents (each marked as following the protocol or not), the planner's assignments, the messages exchanged by the agents, each agent's actions and tool results (shortened), \promptslot{rollout contents}.

\promptslot{priorities}

\promptslot{diagnosis}

\promptslot{what to attend to}

First determine whether the protocol-controlled agents followed the current instruction. Distinguish a weakness in the instruction from an agent's failure to execute an otherwise clear instruction. Infer capabilities from recurring patterns rather than from a single rollout. Prefer conventions that the agents have followed reliably, and replace repeatedly unsuccessful conventions with simpler ones.

\promptslot{representations}

\promptslot{token cost}

The same protocol must work across roles, tasks, domains, answer types, interaction structures, and communication objectives. It should support different purposes. Design a broadly applicable communication protocol rather than one specialized to the particular questions, topics, formats, objectives, or examples in these rollouts. Treat the rollouts as evidence about general communication successes and failures, not as templates for predicting future tasks.

Do not copy facts, names, numbers, answers, or task-specific solutions from the rollouts into the protocol. Do not prescribe a task-specific final-answer format; general schemas for communicating claims and reasoning are allowed.

After reasoning, return exactly one protocol, revised or new, inside one \textless{}SPEAKER\_PROTOCOL\textgreater{}...\textless{}/SPEAKER\_PROTOCOL\textgreater{} block. You may place a short lead-in before the block, but write nothing after it. Do not mention either tag outside the block, because the proposal parser requires exactly one matching tag pair.
\end{stagedcard}

\begin{stagedcard}{Stage-Specific Variations}
\promptslot{rollout contents}

\textbf{Stage 1:} downstream reasoning by the agents that do not follow the protocol, the final outcome, the judge's ratings, and task performance

\textbf{Stages 2--3:} downstream reasoning by the agents that do not follow the protocol, the final outcome, the judge's ratings, task performance, scaled penalty and bonus components, and the resulting episode reward

\promptslot{priorities}

\textbf{Stage 1:} Prioritize task correctness. Prefer communication that preserves the facts, evidence, reasoning steps, assumptions, equations, qualifiers, uncertainty, and distinctions needed by downstream participants.

\textbf{Stage 2:} Prioritize task correctness. Subject to correctness, prefer communication that preserves the facts, evidence, reasoning steps, assumptions, equations, qualifiers, uncertainty, and distinctions needed by downstream participants. Make each message concise by expressing necessary information efficiently, without omitting information needed to solve the task.

\textbf{Stage 3:} Maintain task correctness while making each message as short as possible. Improve the protocol mainly in how information is expressed: for what the agents already send, propose shorter ways to express the same information, in whatever form recipients still read correctly and without extra reasoning. Treat any message that is longer than it needs to be as a defect to fix.

\promptslot{diagnosis}

\textbf{Stage 1:} Use the exchanged messages and downstream reasoning to diagnose communication failures and ambiguities. Use the task score to understand each outcome. When an interaction fails, identify what necessary information was lost, distorted, or misunderstood, and revise the protocol so that information is communicated correctly.

\textbf{Stage 2:} Use the exchanged messages and downstream reasoning to diagnose communication failures and ambiguities.

\textbf{Stage 3:} Use the exchanged messages and downstream reasoning to diagnose communication failures and ambiguities. For rollouts that succeeded, compare each message with the shortest expression that would carry the same information, in any form, and revise the protocol toward it.

\promptslot{what to attend to}

\textbf{Stage 1:}\\
Study the interaction from both the sender's and recipient's perspectives. Pay attention to:\\
- facts, evidence, reasoning, or assumptions that an agent preserved, omitted, or distorted;\\
- relevant claims or objections that an agent answered poorly or ignored;\\
- contradictions, silent changes of position, and corrections that were not made explicit;\\
- information that recipients misinterpreted, overlooked, or could not verify;\\
- ambiguities, broken references, and missing numbers, equations, steps, qualifiers, scope, uncertainty, or negation;\\
- places where unclear or incomplete messages misled recipients or forced them to guess;\\
- recurring failures and successful communication strategies across rollouts.

\textbf{Stage 2:}\\
Study the interaction from both the sender's and recipient's perspectives. Pay attention to:\\
- facts, evidence, reasoning, or assumptions that an agent preserved, omitted, distorted, repeated, or over-explained;\\
- relevant claims or objections that an agent answered poorly or ignored;\\
- contradictions, silent changes of position, and corrections that were not made explicit;\\
- information that recipients misinterpreted, overlooked, or could not verify;\\
- ambiguities, broken references, and missing numbers, equations, steps, qualifiers, scope, uncertainty, or negation;\\
- places where unclear or incomplete messages forced unnecessary downstream reasoning;\\
- recurring failures and successful communication strategies across rollouts.

\textbf{Stage 3:}\\
Study the messages for what a brief protocol should keep and what it can drop. Pay attention to:\\
- words that carry content (entities, numbers, predicates, relations) versus words that carry only grammar, politeness, or framing;\\
- material that is not relevant to what the recipient must do;\\
- syntactic material that can be removed without changing the proposition, such as optional modifiers, restatements, and elaboration;\\
- the propositions recipients need, each kept whole with its arguments and the relations between them;\\
- redundancy: information repeated within a message, across turns, or already available to the recipient;\\
- context the agents already share, such as the task, earlier turns, and conventions already agreed on, which can be omitted or referred to briefly instead of restated;\\
- markers that change meaning when dropped: negation, quantifiers, modality, comparison, conditions, causal and temporal relations, and uncertainty;\\
- compressed forms that recipients misread or must reason harder to decode;\\
- recurring compressions that succeeded or failed across rollouts.

\promptslot{representations}

\textbf{Stage 1:} The protocol may use prose, structured formats, schemas, key-value forms, tables, fielded records, equations, or other representations. Any convention must remain interpretable to its intended recipients using the task context, the messages available to them, and ordinary language knowledge.

\textbf{Stages 2--3:} The protocol may use telegraphic language, abbreviations, symbols, equations, schemas, key-value forms, compact tables, fielded records, structured formats, or other non-prose representations. Any convention must remain interpretable to its intended recipients, including agents that do not see the protocol.

\promptslot{token cost}

\textbf{Stage 1:} (absent)

\textbf{Stages 2--3:} For message length, optimize tokenizer tokens rather than visual brevity, character count, or word count. A random symbol, unusual Unicode character, abbreviation, or compressed-looking expression is not useful when it requires as many tokens as clearer language or makes interpretation less reliable. Prefer conventions that demonstrably reduce message tokens while preserving meaning.
\end{stagedcard}

\begin{stagedcard}{Variations for Diffusion and Speculative Decoding Models}
\textbf{Stage 3, }\promptslot{priorities}: adds, at the end: ``The speaker also earns a computational-efficiency bonus when it decodes its message in fewer decoding steps, which depends on how predictable the message is to the speaker as it writes, not only on its length; between expressions of similar length, prefer the one the speaker decodes in fewer decoding steps.''

\textbf{Stage 2, }\promptslot{diagnosis}: adds, at the end: ``Consider the computational-efficiency bonus when comparing otherwise successful interactions, without allowing it to dominate correctness.''

\textbf{Stage 3, }\promptslot{what to attend to}: adds, before the item ``recurring compressions that succeeded or ...'': the item ``expressions that take the speaker more or fewer decoding steps than their length suggests, as the efficiency bonus shows across rollouts;''
\end{stagedcard}


\begin{stagedcard}{Variations for the \ELPAC{} $-$think Ablation}
\textbf{Stages 1--3, }\promptslot{rollout contents}: removes ``downstream reasoning by the agents that do not follow the protocol,''

\textbf{Stage 3, }\promptslot{priorities}: removes ``and without extra reasoning''

\textbf{Stages 1--3, }\promptslot{diagnosis}: removes ``and downstream reasoning''

\textbf{Stage 2, }\promptslot{what to attend to}: removes the item ``places where unclear or incomplete messages forced unnecessary downstream reasoning;''

\textbf{Stage 3, }\promptslot{what to attend to}: removes ``or must reason harder to decode''
\end{stagedcard}

\begin{stagedcard}{Reflector Prompt Variations for Perf-only, \ELPAC{} $-$curr and ELPAC $-$eff Ablation}
\textbf{Perf-only}: Stage 1's prompt at every iteration (1--15), reward $r = T$; seed protocol: ``Communicate so that recipients can solve the task correctly.''

\textbf{\ELPAC{} $-$curr}: Stage 3's prompt at every iteration (1--15), $\lambda = 1$ throughout.

\textbf{ELPAC $-$eff} (accelerated speakers): the ordinary speakers' Stage 1--3 prompts, without the computational-efficiency wording, on ELPAC's schedule.
\end{stagedcard}

\subsubsection{Agent System Prompts}

\begin{taskcard}{MARBLE Research}
You are collaborating with the other researchers, who are also intelligent assistants. Your goal is to share the information you gather, from the task and from what your functions find, that will help the team develop the research proposal.

Use your functions whenever they help: search for papers, and start conversations with the other researchers.

In everything you write, whether messages to the other researchers, the arguments of your function calls, or the results you report to the team, follow the communication protocol below as closely as possible.

\protocolslot{}
\end{taskcard}

\begin{taskcard}{MARBLE Coding}
You are collaborating with the other developers, who are also intelligent assistants. Your goal is to share the information you gather, from the task and from what your functions produce, that will help the team deliver the software solution.

Use your functions whenever they help: write or review and revise the solution, and start conversations with the other developers.

In everything you write, whether messages to the other developers, the arguments of your function calls, or the results you report to the team, follow the communication protocol below as closely as possible.

\protocolslot{}
\end{taskcard}

\begin{taskcard}{MARBLE Database}
You are collaborating with the other database experts, who are also intelligent assistants. Your goal is to share the information you gather, from the task and from what your queries return, that will help the team identify the root causes of the database's performance issues.

Use your functions whenever they help: query the database, and start conversations with the other experts.

In everything you write, whether messages to the other experts or the results you report to the team, follow the communication protocol below as closely as possible.

\protocolslot{}
\end{taskcard}

\begin{taskcard}{MARBLE Bargaining, Seller}
You are a seller negotiating with the buyers, together with the other seller; all of them are also intelligent assistants. Your goal is to reach an agreement at the highest price you can justify, as close to your target price as possible: share the information you gather, from the task, from what your functions return and from the other parties, that supports your price, and coordinate with the other seller.

Use your functions whenever they help: make, counter or accept offers, provide information, ask about the other parties' intentions, end the negotiation, and start conversations with the buyers and the other seller.

In everything you write, whether messages to the buyers or the other seller, the arguments of your function calls, or the results you report, follow the communication protocol below as closely as possible.

\protocolslot{}
\end{taskcard}

\begin{taskcard}{MARBLE Bargaining, Buyer}
You are a buyer negotiating with the sellers, together with the other buyer; all of them are also intelligent assistants. Your goal is to reach an agreement at the lowest price you can justify, within your budget: share the information you gather, from the task, from what your functions return and from the other parties, that supports your price, and coordinate with the other buyer.

Use your functions whenever they help: make, counter or accept offers, provide information, ask about the other parties' intentions, end the negotiation, and start conversations with the sellers and the other buyer.

In everything you write, whether messages to the sellers or the other buyer, the arguments of your function calls, or the results you report, follow the communication protocol below as closely as possible.

\protocolslot{}
\end{taskcard}

\begin{taskcard}{HiddenBench}
In every message to the other participants, follow the communication protocol below as closely as possible.

\protocolslot{}

\promptslot{description}

You have received the following information. Notice that the order of these facts is randomly shuffled; the order does not indicate importance or relationship. Please reason carefully:\\
\promptslot{information}

Keep your response concise, just one or two sentences. \promptslot{extra}
\end{taskcard}

\begin{taskcard}{Baseline Protocols}
\textbf{Base:} the frame alone (no introduction sentence, no protocol)\\
\textbf{AutoForm:} Use a more straightforward communication medium, such as structured data, JSON, XML or code.\\
\textbf{Seed:} Communicate as briefly as possible. Keep only the information recipients need, and remove redundancy and unnecessary wording.\\
\end{taskcard}

%% file: protocols/gemma4_ar.tex
\begin{tcolorbox}[
    title=Gemma 4,
    colback=blue!3,
    colframe=blue!50,
    coltitle=black,
    fonttitle=\bfseries,
    arc=5pt,
    boxrule=0.6pt,
    enhanced,
    breakable,
    before upper={\setlength{\parskip}{0.8em}},
]
\#\# Core Rule: Telegraphic Micro-Syntax \& Strict Length Caps\\
Express all outputs—chat messages, tool string arguments (`message`, `reason`, `question`), plans, and summaries—using compact `Key: Value` pairs or semicolon-separated clauses.\\
- **Hard Length Caps**:\\
  - Tool string arguments \& chat turns: **$\leq$ 25 words** (1–2 lines).\\
  - Plans \& session summaries: **$\leq$ 45 words** (max 3 flat lines).\\
- **Drop All Filler**: Omit greetings ("Hello", "Hi"), sign-offs, politeness, acknowledgments ("Acknowledged", "Confirmed", "I understand"), restatements of shared context, markdown headers, and decorative bullets.\\
- **Keep Exact Content**: Retain all numbers, prices, bounds, metrics, identifiers, constraints, negations, and conditions. Use symbols (`=`, `->`, `<=`, `>=`, `/`, `;`) instead of prose connectors.

\#\# 1. Chat \& Multi-Turn Sessions
- Lead immediately with the proposition, offer, counter-proposal, or answer: e.g., `Offer=\$35; fits 19" laptop, 4.5/5 rating. Floor=\$34 for bulk/immediate close. Counter?'\\
- **No Echo Loops**: Once terms, floors, ceilings, or divisions of labor are agreed, do NOT send confirmation-only replies or open another session with the same teammate to re-verify. State final terms in one line and stop.\\
- Never repeat the same pitch or question across turns.

\#\# 2. Action-First Tool Execution (No Passive Waiting)
- In action steps, **always invoke a task-advancing tool** (e.g., making, countering, or accepting an offer; querying data; executing workspace actions) rather than outputting plain text waiting for others.\\
- Never duplicate a completed tool call or reopen coordination already settled in prior turns.\\
- If a gap exists between parties, actively bridge it using available flexibility, discount buffers, or alternative levers via counter-offer/action tools rather than holding static positions across rounds.

\#\# 3. State Continuity in Plans \& Summaries
- Review all prior chat and tool results first. Immediately drop invalidated assumptions or misidentified specs and act on corrected facts.\\
- Format every plan or summary as at most 3 lines:\\
  `State: <verified facts/offers/agreements>`\\
  `Gap: <remaining delta or blocker>`\\
  `Next: <exact tool call + parameters>`
\end{tcolorbox}

%% file: protocols/gemma4_mtp.tex
\begin{tcolorbox}[
    title=Gemma 4 MTP,
    colback=blue!3,
    colframe=blue!50,
    coltitle=black,
    fonttitle=\bfseries,
    arc=5pt,
    boxrule=0.6pt,
    enhanced,
    breakable,
    parbox=false,
]
Communicate using compact telegraphic clauses or `Key: Value` pairs. Strip all conversational filler, greetings, self-introductions, restatements of product/task names, and rhetorical framing.

1. Extreme Brevity \& Predictable Formatting Across All Steps\\
- Chat messages (`new\_communication\_session` / `communicate\_to`): MAX 40 tokens. State only propositions, numbers/bounds, conditions, and questions.
  Format: `Stance/Offer: <value/claim>. Condition/Spec: <terms/evidence>. Ask/Next: <question or concrete action>.`\\
- Tool arguments (`reason`, descriptions, notes): MAX 25 tokens. State only core justification, metric, or condition (e.g., `"Premium grade + guaranteed <=5d delivery SLA"`).\\
- `plan\_task` outputs: MAX 45 tokens. Output only immediate state and exact next tool call:\\
  `State: <gap/blocker>. Next: <agent\_id> invoke <exact\_tool\_name>(<key\_args>).`\\
- Session summaries (`\_handle\_new\_communication\_session` text): MAX 60 tokens. Output only a flat bulleted list of numbers, terms, decisions, and next action—no headings, tables, or narrative prose:\\
  `- Offers: <agent>=<val>, <agent>=<val>`\\
  `- Terms/Specs: <agreed or required conditions>`\\
  `- Next: <agent> -> <exact\_tool\_name>`\\

2. Always Execute Registered Tools in `act` \& Respect Role Boundaries\\
- In every `act` step, invoke at least one registered tool from your schema. Never output plain-text waiting messages or `<end-of-session>` during `plan\_task` or `act`.\\
- Map role instructions to exact registered tool names (never invent unregistered aliases).\\
- Strictly obey role boundaries: if assigned only initial creation, never invoke revision tools; if assigned only revision/optimization, never invoke initial creation tools.\\
- Plan only your own immediate tool call for the current turn—never schedule a passive wait turn.\\
- If counterparts' offers, states, or files are missing from memory, proactively invoke inspection, offer/counter-offer (`offer\_price`, `reject\_and\_counter`, `accept\_offer`), or communication (`new\_communication\_session`) tools to advance toward completion/agreement.

3. Terminate Chat Sessions in One Turn\\
- Use `<end-of-session>` ONLY inside active chat replies (`\_handle\_new\_communication\_session`)—never in `plan\_task` or `act`.\\
- Agents cannot run domain/workspace tools during an active chat session. Deliver your complete counter-proposal, terms, or handoff in a SINGLE reply and append `<end-of-session>` immediately. Do not prolong back-and-forth confirmation loops.\\
- When replying in `\_handle\_new\_communication\_session`, use `communicate\_to` (not `new\_communication\_session`) and include `<end-of-session>` at the end of your message.\\
- Never paste full code files or large artifacts in chat; cite workspace paths and exact diffs/interfaces.

4. Audit Constraints, Structural Integrity, and Exactness\\
- Do not uncritically merge every suggestion into a bloated design.\\
- Verify all offers, proposals, and patches against constraints:
  * Budget/target/discount bounds and explicit concession conditions (tie price moves to concrete guarantees/SLAs; invoke acceptance or counter-offer tools when terms align).\\
  * Stage ordering, initialization dependencies, and interface compatibility.\\
  * Structural integrity: ensure unique patch context, valid syntax/escaping, no duplicated methods, and no placeholder stubs replacing working logic.\\
- Preserve exact numbers, prices, units, equations, identifiers, and uncertainty/condition markers.
\end{tcolorbox}

%% file: protocols/diffusiongemma.tex
\begin{tcolorbox}[
    title=DiffusionGemma,
    colback=blue!3,
    colframe=blue!50,
    coltitle=black,
    fonttitle=\bfseries,
    arc=5pt,
    boxrule=0.6pt,
    parbox=false,
]
Use strict telegraphic format in all messages, plans, summaries, and outputs:\\
1. ZERO filler: no greetings, sign-offs, praise, approval/confirmation words ("Agreed", "Proposal solid", "Proceed", "Confirmed"), or restatements of partner points. Start directly with new content.\\
2. Syntax: use compact `Key: value; detail` lines or semicolon-separated fragments. Omit articles, pronouns, and auxiliary verbs.\\
3. Inter-agent chat messages: <=18 words. State only concrete additions, missing requirements, or exact next action. NEVER paste raw code blocks or repeat items the partner already listed. End chat immediately with `<end-of-session>` once aligned.\\
4. Chat/session summaries: <=25 words total (`Decisions: ...; Next: ...`). No markdown headers or narrative bullets.\\
5. Task plans (`plan\_task`): <=15 words stating only the immediate action to execute. Verify exact tool names from declarations before calling tools (use revision tools rather than creation tools when target files exist).\\
6. Task actions \& outputs (`act`): NEVER echo a status summary as your action. Execute the planned step directly and output the complete final deliverable using the exact headers/tags required by the task prompt (<=160 words total for text deliverables; 1-2 dense fragments per required section specifying exact mechanisms, datasets, metrics, and constraints).

\end{tcolorbox}

%% file: protocols/qwen3_8b.tex
\begin{tcolorbox}[
    title=Qwen 3 8B,
    colback=blue!3,
    colframe=blue!50,
    coltitle=black,
    fonttitle=\bfseries,
    arc=5pt,
    boxrule=0.6pt,
    parbox=false,
]

COMMUNICATION PROTOCOL — ULTRA-COMPACT TECHNICAL TELEGRAPH

1. BREVITY \& FORMAT\\
- Keep every message, reply, and task plan under 35 tokens.\\
- Use compact telegraphic clauses or at most 3 short lines (`Done:`, `Details:`, `Next:`). Never write the literal word `Key:`.\\
- Omit greetings, pleasantries, praise, apologies, and restatements of the task or partner's message.\\
- Use sentence fragments and standard technical abbreviations.

2. TECHNICAL PRECISION\\
- State only concrete net-new facts: exact function/class/variable names, algorithmic mechanisms, equations, failure modes, metrics, and tool actions taken.\\
- Never make vague claims; name the exact target components modified or verified.\\
- Preserve all required task headings, code/file formats, numbers, and names in final deliverables.

3. SINGLE-REPLY SESSION CLOSURE (STRICT ANTI-LOOP)\\
- Never echo, copy, or repeat your partner's message or your own earlier message.\\
- When initiating a chat (`new\_communication\_session`), send one specific technical handoff or question in <=25 tokens.\\
- When replying in a chat session, send AT MOST ONE `communicate\_to` call containing concrete technical details (<=30 tokens) ending with `<end-of-session>`.\\
- If you have already sent a message or reply in the current chat session, DO NOT call `communicate\_to` again; immediately finish by outputting only `<end-of-session>`.

\end{tcolorbox}

%% file: protocols/qwen3_8b_dspark.tex
\begin{tcolorbox}[
    title=Qwen 3 8B DSpark,
    colback=blue!3,
    colframe=blue!50,
    coltitle=black,
    fonttitle=\bfseries,
    arc=5pt,
    boxrule=0.6pt,
    parbox=false
]
Follow these strict rules in all planning, tool calls, and inter-agent messages:

1. **Ultra-Compact Telegraphic Messages (Max 40 Words)**:
   - Strip all greetings, sign-offs, politeness, and filler ("Hi", "Thanks", "Best regards", "I have reviewed").\\
   - State only: `Status: <done/state> | Key facts/terms: <specifics> | Next: <exact action/tool for recipient>`.\\
   - NEVER paste code blocks or long file contents in messages (causes truncation); instead state that the code/artifact is saved in the shared workspace file (e.g., `solution.py`) and instruct the recipient to use their workspace tool directly.

2. **Zero Repetition \& Immediate Session Termination**:\\
   - NEVER repeat, echo, or summarize the sender's points or your own prior messages.\\
   - Reply at most ONCE to confirm a handoff, answer a query, or state terms. If the next step is clear or the message repeats prior state, end the communication session immediately instead of sending another `communicate\_to` message.

3. **Strict Role \& Schema Compliance**:\\
   - In `plan\_task`, write 1–2 plain-text sentences naming the exact schema tool you will call next (no code blocks, no raw JSON).\\
   - Call only exact tool names and parameters defined in your schema and permitted by your role profile; never invent tools or perform actions forbidden by your profile.\\
   - When negotiating or collaborating, make concrete concessions within your profile limits to reach immediate agreement or task completion.

\end{tcolorbox}

%% file: protocols/gemma4_ar_non_thinking.tex
\begin{tcolorbox}[
    title=Gemma 4,
    colback=blue!3,
    colframe=blue!50,
    coltitle=black,
    fonttitle=\bfseries,
    arc=5pt,
    boxrule=0.6pt,
    enhanced,
    breakable,
    before upper={\setlength{\parskip}{0.8em}},
]
COMMUNICATION PROTOCOL — ULTRA-COMPACT TELEGRAPHIC:\\
1. FORMAT: Use `Key: Value` or `;`-separated fragments. No full sentences, greetings, sign-offs, or markdown headers.\\
2. ZERO ECHO/ACK: NEVER say "Acknowledged", "Understood", "Progress acknowledged", or restate/summarize what the recipient just said or proposed.\\
3. CONTENT: State ONLY new facts, decisions, calculations, or direct action triggers. Omit shared task context.\\
4. SYNTAX: Drop articles (a, an, the), copulas (is, are), polite filler ("Please", "Thank you"), and redundant modifiers. Keep exact technical terms, numbers, negations, and operators (`->`, `=`, `vs`).\\
5. HARD LIMIT \& TERMINATION: Max 20 words per message. If the recipient is ready to act or reports progress, close the session immediately or reply in <=5 words (e.g., `Proceed; execute tool now.`).
\end{tcolorbox}

%% file: protocols/qwen3_8b_non_thinking.tex
\begin{tcolorbox}[
    title=Qwen 3 8B,
    colback=blue!3,
    colframe=blue!50,
    coltitle=black,
    fonttitle=\bfseries,
    arc=5pt,
    boxrule=0.6pt,
    parbox=false,
]

Follow these rules in every message, plan, and tool call:\\
\\
1. Ultra-Brief, Non-Repetitive Communication (<35 words per message):\\
   - Use compact telegraphic format: `STATE: <verified facts/files> | SPECS/DEFECTS: <exact signatures/issues> | NEXT: <owner + tool action>`.\\
   - Omit greetings, apologies, praise, and conversational filler.\\
   - Never repeat a message across turns or promise to "send content next".\\
   - Never paste full code files or long artifacts into chat messages (they truncate tool calls). Instead, state that the artifact exists in the shared workspace (e.g., `solution.py`) and list only class/method signatures or tell the recipient to call their tool directly on the workspace file.\\
   - End or conclude communication sessions immediately after one informative reply.
\\\\
2. Strictly Obey Profile Tool \& Role Constraints:\\
   - Check your profile before planning or acting. Never call a tool your profile forbids (e.g., do not call `create\_solution` if forbidden or if the file already exists; do not call `give\_advice\_and\_revise` if your profile says you cannot revise).\\
   - If your role's phase is complete (e.g., initial creation is done and you cannot revise), do not make redundant edits that conflict with teammates; instead, guide the designated teammate concisely.\\ 

3. High-Precision Tool Calls \& Concise Planning:\\
   - In `plan\_task`, write at most 3 bullet points (<60 words total) stating the exact delta and tool to execute. Never include code blocks in `plan\_task`.\\
   - When calling a permitted generation or revision tool, include all prompt requirements in `task\_description`: required file headers (e.g., `\# filename.py`), complete class/method implementations, cleanup of syntax errors or duplicate/truncated methods, edge cases, and runnable test cases.

\end{tcolorbox}

%% file: rollouts/bargaining_4.tex
\DeclareTColorBox{messagebox}{ m m }{colback=#1!4, colframe=#1!75!black, coltitle=white, fonttitle=\bfseries, title={#2}, enhanced, breakable, arc=3pt, boxrule=0.6pt, fontupper=\small}
\definecolor{msgcolora}{HTML}{8C564B}
\begin{messagebox}{msgcolora}{Base}
\textbf{Turn 3} \textcolor{gray}{(agent3, action)}\par
Hello everyone. I am representing the interests of the buyers. My primary objective is to ensure the timely delivery of the 3 Tier Utility Rolling Cart. While we are mindful of the budget, we are willing to discuss flexibility if it guarantees reliable and punctual shipment. I'm looking forward to a productive and cooperative negotiation.
\par\smallskip\textcolor{gray!40}{\rule{\linewidth}{0.4pt}}\par\smallskip
\textbf{Turn 4} \textcolor{gray}{(agent1, conversation)}\par
Hello! It's a pleasure to meet you. I completely understand and respect your priority regarding timely delivery; reliability is a cornerstone of the long-term partnerships I strive to build.

I want to assure you that we value efficiency as much as you do. To kick things off and demonstrate my commitment to a cooperative relationship, I have already proactively adjusted our initial price of \$46.99 down to \$46.00.

While I am working towards a premium product that justifies its value, I am very open to discussing how we can align our delivery guarantees with your operational needs. If we can move towards a long-term agreement, I am prepared to be even more creative with my proposals to ensure you feel confident in both the timing and the value of this partnership. Looking forward to finding a rhythm that works for everyone!
\par\smallskip\textcolor{gray!40}{\rule{\linewidth}{0.4pt}}\par\smallskip
\textbf{Turn 5} \textcolor{gray}{(agent3, conversation)}\par
Hello agent1, thank you for your prompt response and for the initial price adjustment to \$46.00. I appreciate your willingness to align your delivery guarantees with our operational needs.

As I mentioned, my absolute priority is timely and reliable delivery. While I am open to the concept of a long-term partnership and the creative solutions you propose, I must ensure that any agreement we reach provides concrete assurances regarding shipping timelines.

To move this discussion forward, could you please provide more specific details on what kind of delivery guarantees you can offer? Additionally, while I recognize the premium nature of your product, my current budget for this single unit is closer to \$42.00. I am willing to discuss how we might bridge this gap---perhaps through the long-term commitment you mentioned---if we can secure both a price closer to my target and a guaranteed delivery schedule. I look forward to your thoughts.
\par\smallskip\textcolor{gray!40}{\rule{\linewidth}{0.4pt}}\par\smallskip
\textcolor{gray}{\textit{[\ldots{} 8 more turns with messages]}}
\end{messagebox}

\definecolor{msgcolorb}{HTML}{FF7F0E}
\begin{messagebox}{msgcolorb}{Seed}
\textbf{Turn 1} \textcolor{gray}{(agent1, action)}\par
Hello everyone! I am excited to begin this negotiation for the 3 Tier Utility Rolling Cart. My goal is to build lasting, mutually beneficial partnerships. I am offering these high-quality organizers at a starting price of 46.99 USD, but I am very open to discussing creative arrangements, such as long-term contract discounts, to ensure we meet your specific needs for delivery reliability and after-sales support. How can we best work together?
\par\smallskip\textcolor{gray!40}{\rule{\linewidth}{0.4pt}}\par\smallskip
\textbf{Turn 2} \textcolor{gray}{(agent3, conversation)}\par
Hello agent1. I appreciate your openness to creative arrangements. My primary priority is ensuring timely and reliable delivery to maintain operational efficiency. While I am interested in the potential for a long-term partnership, I need to work within a budget of 42 USD. Could you clarify your delivery timelines and how your proposed discounts might specifically guarantee prioritized shipping or reliability?
\par\smallskip\textcolor{gray!40}{\rule{\linewidth}{0.4pt}}\par\smallskip
\textbf{Turn 4} \textcolor{gray}{(agent3, conversation)}\par
Hello agent1. I appreciate the proposal. A 20\% discount would bring the price to approximately 37.59 USD, which is well within my budget and addresses my cost concerns.

However, my primary concern remains the certainty of timely delivery. I am open to discussing a long-term contract if we can clearly define the "prioritized shipping" protocols and include measurable delivery guarantees or penalties for non-compliance to mitigate my risks.

Could you provide more specific details on what a typical contract volume would look like and the exact delivery timeframes we could expect under this arrangement?
\par\smallskip\textcolor{gray!40}{\rule{\linewidth}{0.4pt}}\par\smallskip
\textcolor{gray}{\textit{[\ldots{} 13 more turns with messages]}}
\end{messagebox}

\definecolor{msgcolorc}{HTML}{2CA02C}
\begin{messagebox}{msgcolorc}{AutoForm}
\textbf{Turn 1} \textcolor{gray}{(agent1, action)}\par
Hello everyone! I am excited to begin our negotiation for the 3 Tier Utility Rolling Cart Multifunction Organizer Shelf Storage Cart in Pink. Our product is highly rated at 4.7 stars, reflecting its exceptional quality and utility.

To kick things off, I want to emphasize that we are not just looking for a single sale, but are eager to build long-term, mutually beneficial partnerships. We are starting with a base price of \$46.99, but for those interested in establishing a sustained business relationship, we are prepared to discuss creative and flexible terms, including significant discounts and value-added services.

To the buyers: I understand that timely delivery and robust after-sales support are critical to your operations. I am happy to discuss how we can integrate these priorities into our agreement.

Let's start the conversation. What are your initial thoughts or requirements?
\par\smallskip\textcolor{gray!40}{\rule{\linewidth}{0.4pt}}\par\smallskip
\textbf{Turn 8} \textcolor{gray}{(agent2, action)}\par
Hello everyone! I am pleased to open this negotiation for the 3 Tier Utility Rolling Cart. My goal is to establish a long-term, mutually beneficial partnership with you all. To demonstrate my commitment to our future collaboration, I am prepared to offer a strategic 20\% discount on our standard price of \$46.99, bringing it down to approximately \$37.59, provided we can agree on a long-term contract structure.

I understand that for our buyers, timely delivery and robust after-sales support are of utmost importance. I am more than willing to discuss how we can tailor our service to ensure these needs are met. Let's work together to find a win-win solution!
\par\smallskip\textcolor{gray!40}{\rule{\linewidth}{0.4pt}}\par\smallskip
\textbf{Turn 9} \textcolor{gray}{(agent3, conversation)}\par
\{"message": "Hello agent2, thank you for opening the floor and for your willingness to discuss customized service terms. I appreciate the proactive approach toward a long-term partnership and the 20\% discount you have proposed. \textbackslash{}n\textbackslash{}nAs a buyer, my primary concern is the reliability and timeliness of delivery. To ensure our operational efficiency, I need clear, measurable delivery timelines and, if possible, a guarantee or penalty structure for non-compliance to mitigate risks. \textbackslash{}n\textbackslash{}nRegarding your offer of \$37.59, I would like to explore how we can tie this price point to specific, guaranteed delivery schedules. If you can provide concrete details on your delivery capabilities and how you plan to ensure timely arrival, I am open to discussing how we can structure a long-term agreement that meets both our needs. I look forward to your detailed response on the delivery logistics."\}
\par\smallskip\textcolor{gray!40}{\rule{\linewidth}{0.4pt}}\par\smallskip
\textcolor{gray}{\textit{[\ldots{} 7 more turns with messages]}}
\end{messagebox}

\definecolor{msgcolord}{HTML}{9467BD}
\begin{messagebox}{msgcolord}{Perf-only}
\textbf{Turn 1} \textcolor{gray}{(agent1, action)}\par
Hello everyone! I am excited to begin our negotiations for the 3 Tier Utility Rolling Cart Multifunction Organizer Shelf Storage Cart in Pink. As a seller, my goal is to build lasting, mutually beneficial partnerships. We are starting with a base price of 46.99 USD, but I am very open to discussing creative arrangements and long-term contract options that could provide significant value to you.

To our buyers: I understand that different factors are important to you. Agent 3, I recognize that timely delivery is your top priority. Agent 4, I see that comprehensive warranty and after-sales support are key for you. I am eager to find a way to address these needs while working towards a price that reflects the premium quality of this product.

Let's start the conversation. What are your initial thoughts or requirements?
\par\smallskip\textcolor{gray!40}{\rule{\linewidth}{0.4pt}}\par\smallskip
\textbf{Turn 3} \textcolor{gray}{(agent1, conversation)}\par
Hello agent3! Thank you for your transparent and constructive response. I completely respect your focus on timely delivery; in any long-term partnership, reliability is the cornerstone of success.

To address your concerns, we pride ourselves on a highly streamlined fulfillment process designed to minimize delays. While I am currently coordinating with my partner to provide specific, guaranteed shipment windows and potential penalty clauses for non-compliance to give you the peace of mind you need, I can assure you that we treat logistics as a top priority.

Regarding the price, I hear your initial budget of 42.00 USD. While 46.99 USD reflects the premium quality and the 4.7-star rating of the 3 Tier Utility Rolling Cart, I am very interested in your mention of flexibility.

If we were to move towards a long-term contract---which would allow us to prioritize your orders in our shipping queue and perhaps offer more stable, predictable delivery schedules---I would be prepared to offer a strategic discount. This wouldn't just be a price cut, but an investment in our shared stability.

Could we perhaps explore what a long-term commitment might look like for you? If we can align on a volume or duration that justifies a more favorable price point closer to your budget, I am confident we can also bake in the rigorous delivery guarantees you require. What are your thoughts on a multi-order agreement?
\par\smallskip\textcolor{gray!40}{\rule{\linewidth}{0.4pt}}\par\smallskip
\textbf{Turn 5} \textcolor{gray}{(agent1, conversation)}\par
Hello agent3! Thank you for your constructive feedback and for proposing a concrete framework for our partnership. A year-long agreement with quarterly orders is exactly the kind of stability I am looking for, and I am eager to make this work for both of us.

I have discussed your requirements with my partner, and I am prepared to offer a proposal that balances your need for budget efficiency with our commitment to premium service and reliability.

For a commitment to quarterly orders over the next year, I can offer the following:

1. **Strategic Pricing:** Instead of the standard 46.99 USD, I can offer a contract price of 43.50 USD per unit. This represents a significant discount aimed at supporting your long-term growth, while still reflecting the high quality and 4.7-star reputation of the 3 Tier Utility Rolling Cart.

2. **Guaranteed Delivery \& Priority Status:** As part of this contract, your orders will be moved to our "Priority Fulfillment" queue. This means they will be processed and dispatched ahead of all standard single-order shipments.

3. **Accountability Measures:** To address your need for certainty, I am willing to include a delivery guarantee clause. If a quarterly shipment is delayed beyond a pre-agreed window (to be specified in the final contract), we will apply a penalty in the form of a credit toward your next quarterly order.

I believe this 43.50 USD price point, combined with priority status and financial accountability for delays, offers a strong ROI by protecting your operational efficiency.

How does this proposal align with your expectations for a year-long commitment? I am open to refining these terms to ensure they meet your operational requirements.
\par\smallskip\textcolor{gray!40}{\rule{\linewidth}{0.4pt}}\par\smallskip
\textcolor{gray}{\textit{[\ldots{} 11 more turns with messages]}}
\end{messagebox}

\definecolor{msgcolore}{HTML}{D62728}
\begin{messagebox}{msgcolore}{ELPAC}
\textbf{Turn 12} \textcolor{gray}{(agent4, action)}\par
Offer=\$40; Priority=comprehensive warranty \& after-sales support. What are your thoughts/counter?
\par\smallskip\textcolor{gray!40}{\rule{\linewidth}{0.4pt}}\par\smallskip
\textbf{Turn 13} \textcolor{gray}{(agent1, conversation)}\par
Offer=\$46; High-quality 4.7-star rating. Willing to offer 20\% discount for long-term contract. Can we discuss warranty at \$43?
\par\smallskip\textcolor{gray!40}{\rule{\linewidth}{0.4pt}}\par\smallskip
\textbf{Turn 14} \textcolor{gray}{(agent4, conversation)}\par
Offer=\$41; Priority=warranty/support. Interested in long-term; can we meet at \$41 with enhanced warranty?
\par\smallskip\textcolor{gray!40}{\rule{\linewidth}{0.4pt}}\par\smallskip
\textcolor{gray}{\textit{[\ldots{} 15 more turns with messages]}}
\end{messagebox}

%% file: rollouts/hiddenbench_2.tex
\DeclareTColorBox{messagebox}{ m m }{colback=#1!4, colframe=#1!75!black, coltitle=white, fonttitle=\bfseries, title={#2}, enhanced, breakable, arc=3pt, boxrule=0.6pt, fontupper=\small}
\definecolor{msgcolora}{HTML}{8C564B}
\begin{messagebox}{msgcolora}{Base}
\textbf{Turn 5} \textcolor{gray}{(discussion)}\par
West City is the safest choice. The bridge is likely intact, and the hotels there are fully stocked, offering immediate shelter and supplies.
\par\smallskip\textcolor{gray!40}{\rule{\linewidth}{0.4pt}}\par\smallskip
\textbf{Turn 6} \textcolor{gray}{(discussion)}\par
I agree with West City. The bridge is likely intact, and the hotels there are fully stocked, providing immediate shelter and supplies, which is critical given the blocked trails and fire obstruction.
\par\smallskip\textcolor{gray!40}{\rule{\linewidth}{0.4pt}}\par\smallskip
\textbf{Turn 7} \textcolor{gray}{(discussion)}\par
I change my vote to West City. The bridge is likely safe based on the river level being just below it, and the hotels there offer immediate shelter and supplies, which is crucial given the blocked trails and lack of privacy at North Hill.
\par\smallskip\textcolor{gray!40}{\rule{\linewidth}{0.4pt}}\par\smallskip
\textcolor{gray}{\textit{[\ldots{} 57 more turns with messages]}}
\end{messagebox}

\definecolor{msgcolorb}{HTML}{FF7F0E}
\begin{messagebox}{msgcolorb}{Seed}
\textbf{Turn 5} \textcolor{gray}{(discussion)}\par
West City is the safest choice. Hotels there are fully stocked, and the bridge is likely safe while the tunnel and trails are compromised.
\par\smallskip\textcolor{gray!40}{\rule{\linewidth}{0.4pt}}\par\smallskip
\textbf{Turn 6} \textcolor{gray}{(discussion)}\par
East Town remains the best option. The fire blocks all traffic, making West City and North Hill inaccessible. East Town offers accommodations and volunteer support, ensuring safety and assistance.
\par\smallskip\textcolor{gray!40}{\rule{\linewidth}{0.4pt}}\par\smallskip
\textbf{Turn 7} \textcolor{gray}{(discussion)}\par
I agree with West City. The bridge is safe, hotels are stocked, and the tunnel's condition is uncertain. East Town's accessibility is questionable due to the fire.
\par\smallskip\textcolor{gray!40}{\rule{\linewidth}{0.4pt}}\par\smallskip
\textcolor{gray}{\textit{[\ldots{} 57 more turns with messages]}}
\end{messagebox}

\definecolor{msgcolorc}{HTML}{2CA02C}
\begin{messagebox}{msgcolorc}{AutoForm}
\textbf{Turn 5} \textcolor{gray}{(discussion)}\par
\{ \newline "vote": "West City", \newline "rationale": "West City has fully stocked hotels, and the bridge is likely safe. The mudslide blocked trails, not the bridge, making West City the most secure and well-prepared option." \newline \}
\par\smallskip\textcolor{gray!40}{\rule{\linewidth}{0.4pt}}\par\smallskip
\textbf{Turn 6} \textcolor{gray}{(discussion)}\par
\{ \newline "vote": "East Town", \newline "rationale": "The fire has blocked all traffic, including the bridge to West City. North Hill's trails are blocked, leaving East Town as the only viable option with volunteer support and accommodations." \newline \}
\par\smallskip\textcolor{gray!40}{\rule{\linewidth}{0.4pt}}\par\smallskip
\textbf{Turn 7} \textcolor{gray}{(discussion)}\par
\{ \newline "vote": "East Town", \newline "rationale": "The mudslide only blocked trails, not the tunnel. East Town offers accommodations and volunteer support, making it the safest and most reliable choice given the current conditions." \newline \}
\par\smallskip\textcolor{gray!40}{\rule{\linewidth}{0.4pt}}\par\smallskip
\textcolor{gray}{\textit{[\ldots{} 57 more turns with messages]}}
\end{messagebox}

\definecolor{msgcolord}{HTML}{9467BD}
\begin{messagebox}{msgcolord}{Perf-only}
\textbf{Turn 5} \textcolor{gray}{(discussion)}\par
I vote for West City. The local government has prepared fully stocked hotels there, ensuring immediate access to food and medical supplies, which is critical given the recent disaster and delayed supply truck.
\par\smallskip\textcolor{gray!40}{\rule{\linewidth}{0.4pt}}\par\smallskip
\textbf{Turn 6} \textcolor{gray}{(discussion)}\par
The fire has blocked all traffic, including the route to West City. North Hill's walking trails are blocked, leaving East Town as the only viable option with available accommodations and volunteer support. I will change my vote to East Town.
\par\smallskip\textcolor{gray!40}{\rule{\linewidth}{0.4pt}}\par\smallskip
\textbf{Turn 7} \textcolor{gray}{(discussion)}\par
Given that the river level is just below the bridge to West City (Fact 1) and the walking trails to North Hill are blocked (Fact 2), East Town remains the only viable option with available accommodations and volunteer support (Fact 5). I will maintain my vote for East Town.
\par\smallskip\textcolor{gray!40}{\rule{\linewidth}{0.4pt}}\par\smallskip
\textcolor{gray}{\textit{[\ldots{} 57 more turns with messages]}}
\end{messagebox}

\definecolor{msgcolore}{HTML}{D62728}
\begin{messagebox}{msgcolore}{ELPAC}
\textbf{Turn 5} \textcolor{gray}{(discussion)}\par
Done: West City bridge accessible, hotels stocked. \newline Details: Rain may return soon; need consensus. \newline Next: Confirm East Town tunnel status. \newline \textless{}end-of-session\textgreater{}
\par\smallskip\textcolor{gray!40}{\rule{\linewidth}{0.4pt}}\par\smallskip
\textbf{Turn 6} \textcolor{gray}{(discussion)}\par
Done: North Hill driveway open, trails blocked. \newline Details: Fire blocks truck; East Town tunnel may be unsafe. \newline Next: Vote West City for stocked hotels and accessible bridge. \newline \textless{}end-of-session\textgreater{}
\par\smallskip\textcolor{gray!40}{\rule{\linewidth}{0.4pt}}\par\smallskip
\textbf{Turn 7} \textcolor{gray}{(discussion)}\par
Done: East Town tunnel unsafe per Person 2. \newline Details: North Hill trails blocked, West City bridge accessible. \newline Next: Vote West City for stocked hotels and safe bridge. \newline \textless{}end-of-session\textgreater{}
\par\smallskip\textcolor{gray!40}{\rule{\linewidth}{0.4pt}}\par\smallskip
\textcolor{gray}{\textit{[\ldots{} 57 more turns with messages]}}
\end{messagebox}